\documentclass[11pt]{article}

\usepackage[final]{acl}

\usepackage{times}
\usepackage{latexsym}
\usepackage{makecell}

\usepackage[T1]{fontenc}

\usepackage[utf8]{inputenc}

\usepackage{microtype}

\usepackage{inconsolata}
\usepackage{svg}

\usepackage{graphicx}
\usepackage{placeins}

\usepackage{amsmath}
\usepackage{multirow}
\usepackage{pifont}
\usepackage[table]{xcolor}   
\usepackage{booktabs}        
\usepackage{longtable}
\usepackage{amssymb}
\usepackage{hyperref}
\usepackage{tabularx}
\usepackage{multirow}

\definecolor{TrainLoneLtwo}{RGB}{255,249,220} 
\definecolor{TrainLoneDys}{RGB}{222,235,247}  %

\title{Mixture-of-Readers (MoRe): Enabling Scanpath Generation for Different Reader Groups
\thanks{Accepted to Findings of the Association for Computational Linguistics: EACL 2027.}}

\author{Anna Bondar \\
  University of Zurich  \\
  \texttt{anna.bondar@uzh.ch} \\\And
  David Robert Reich \\
  University of Zurich  \\
  \texttt{davidrobert.reich@uzh.ch}
  \And
  Lena Ann Jäger \\
  University of Zurich  \\
  \texttt{lenaann.jaeger@uzh.ch}
  }

\begin{document}
\maketitle
\begin{abstract}
Eye movements during reading constitute a rich behavioural signal of moment-to-moment cognitive processing. As such, they have long served as a central dependent variable in psycholinguistic research, and, recently, have been leveraged for cognitively enhancing language models. 
However, eye-tracking data are scarce, which has motivated the development of deep learning models of eye movements during reading. Previous work has shown that these models benefit from training on multiple reader groups, partly because this increases the amount of training data. A central limitation of previous approaches, however, is that, despite being trained on heterogeneous data, the models generate overly homogeneous scanpaths and fail to capture group-specific reading patterns. Preserving such group-level differences is important for both psycholinguistic and NLP research. In this paper, we introduce Mixture-of-Readers (MoRe), a model based on a mixture-of-experts architecture for generating group-specific scanpaths. We experiment with different routing mechanisms and evaluate our approach by predicting scanpaths for dyslexic and neurotypical L1, as well as L2 readers across English and Danish. We evaluate the models in terms of predictive performance and their ability to preserve scanpath diversity between and within reader groups. We further analyse the expert selection patterns across the reader groups.
\end{abstract}

\begin{figure*}[th]
    \centering
    \includegraphics[width=1\linewidth]{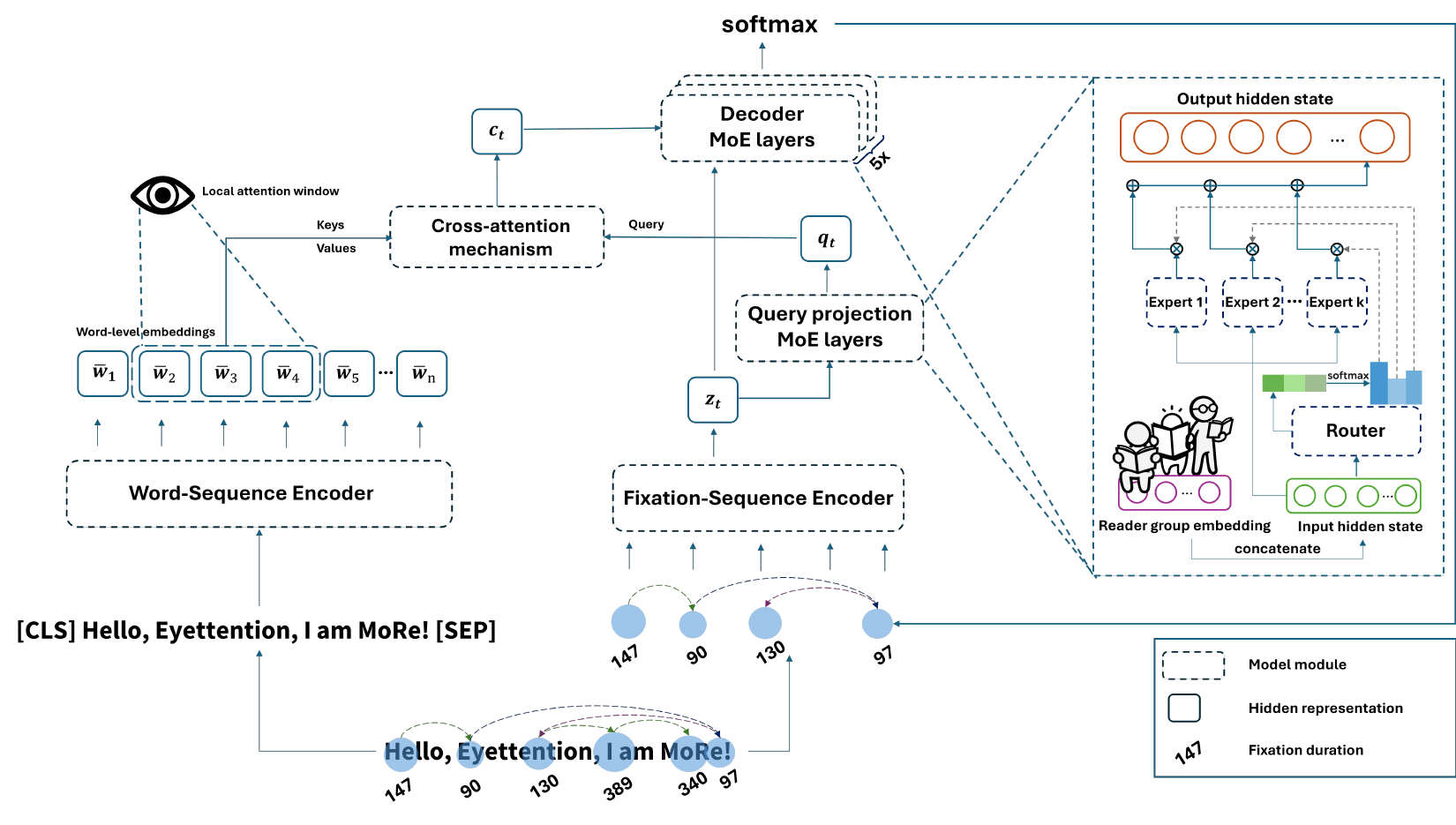}
    \caption{Architecture of the Mixture-of-Readers (MoRe) model for reader-group-conditioned scanpath generation. MoE layers are introduced into the query projection layer and/or the decoder of Eyettention. The figure illustrates the soft-routing configuration, in which the router uses the input hidden state and reader-group embedding to assign weights to the experts. The blue discs illustrate fixations, the numbers under them are fixation durations.}
    \label{fig:MoRe}
\end{figure*}

\section{Introduction}

Eye movements in reading constitute a rich behavioural signal that reflects moment-to-moment cognitive processing. They provide insights into how humans allocate attention, integrate linguistic information, and develop a coherent representation of text during comprehension.

The eye-tracking signal has long been leveraged in psychology (\citealp{rayner1998eyemi, kliegl2017eye, kliegl2006tracking} inter alia) to study cognitive mechanisms involved in reading, and more recently in Natural Language Processing (NLP)~\citep{survey_cogn,berzak2026eyetracking}, where gaze has been used as a supervision signal, an auxiliary input, or feedback information for model training. Beyond NLP, eye-movement signals have also been used to infer reader characteristics~\citep{dysl_class,read_comp,reich2022inferringna,Nerusil2021HolisticDyslexia, adhd_deng, eyebench} and distinguish between different reading tasks~\citep{reading_tasks, shubi-etal-2025-decoding}. Many of the outlined applications are data-greedy, requiring large volumes of human-recorded gaze data. However, despite a growing body of eye-movement research and emerging low-cost alternatives, collecting eye-tracking data remains expensive and time-consuming, which limits both the scale and, crucially, the diversity of available corpora. To mitigate data scarcity, researchers have applied generative models of reading. First, they used computational cognitive models~\citep{reichleraynerpollatsek2003} for a range of NLP downstream tasks~\citep{sood_2020,meiri-etal-2025-deja}. Those models rely on explicit assumptions about human language processing and were primarily developed to test psychological theories of oculomotor control and language processing  in  reading. More recently, purely data-driven generative models of eye movements have been developed and applied to improve language models on tasks such as natural language understanding~\citep{deng2023, deng2024, reich-etal-2024-reading} and reward modelling~\citep{pupil_becomes, lopez-cardona2025seeing, aleyegnment}. 

Because reading behaviour depends not only on the presented stimuli, but also on reader properties such as language background, reading proficiency, and cognitive characteristics, scanpaths (i.e., an alternating sequence of fixations and saccades) vary systematically across reader groups. At the same time, current generative models of eye movements are often trained on heterogeneous populations with a single shared set of parameters. While such training can improve overall performance, it may also encourage the model to prioritise what is common across groups and to underrepresent patterns that are specific to individual populations, effectively producing an averaged scanpath.


However, generating diverse, group-specific scanpaths is important for downstream applications that rely on eye movements as a cognitively informative signal. In particular, retaining group-specific variation may improve tasks that seek to infer reader characteristics from gaze data, as well as NLP approaches that leverage reading behaviour to incorporate human processing signals into model training or evaluation. Prior work has demonstrated that cognitively enhanced NLP models trained on diverse scanpaths outperform models trained only on neurotypical native readers' scanpaths~\citep{reich-etal-2024-reading}. Synthetic gaze data from varied populations can also support psycholinguistic research for the investigation of group-level differences, by generating pilot data for studies with human participants, setting priors in Bayesian models of human processing, conducting statistical power analyses, and developing pipelines for data processing before the human data samples are available~\citep{eyettention_2}.
To enable the generation of group-specific eye movements, we develop a Mixture-of-Readers (MoRe) model, based on a mixture-of-experts architecture~\citep{moe}, that can generate scanpaths for different populations. We evaluate our approach by predicting eye movements for L1 readers with and without dyslexia, and neurotypical non-native readers across English and Danish. The model introduced in the paper can be extended to other reader groups. We assess the models beyond predictive accuracy by analysing whether they reproduce the within-group variability and between-group differences in reading behaviour. We also investigate how the router distributes the weights across the experts for the different groups and if the group-level differences are reflected in the expert choices. Our implementation is made available at~\url{https://github.com/annabondar3/MoRe}.

\section{Related Work}

\subsection{Computational Models of Eye Movements in Reading}
Early work on modelling eye movements in reading was primarily motivated by psycholinguistic theory development: models were designed to explain how readers recognise and process words, allocate attention, and integrate linguistic information over time. Accordingly, these approaches are largely mechanistic process models that model how  properties of the text (e.g., word length, syntactic and semantic structure) or properties of the reader (e.g., tired, non-native) or the task or type of reading  (e.g., skimming, mindless reading) affect observable reading behaviour. Rather than optimising predictive performance on large datasets, these models are typically evaluated  by testing whether proposed assumptions about human text processing encoded in the models could reproduce patterns observed in gaze data and make predictions about human reading behaviour that are then tested in new experiments~\citep{reichleraynerpollatsek2003, engbert2002621, seam, uber}. More recently, purely data-driven and theory-agnostic models of eye movements in reading have been developed with the goal of learning to generate scanpaths that closely match human reading behaviour directly from recorded gaze data, rather than being based on psycholinguistic theories. Among current state-of-the-art models are Eyettention~\citep{eyettention}, a neural sequence-to-sequence model that conditions on the input sentence and generates word-level fixation sequences, and ScanDL~\citep{scandl, scandl2}, a text-conditioned diffusion model capable of generating fixation locations and durations at the sentence and text level. Both models demonstrate strong performance in predicting eye movements for native neurotypical readers. Eyettention has also been evaluated for cross-population transfer (to L2 readers and L1 readers with dyslexia) and shows robust generalisation~\citep{reich-etal-2024-reading}. We extend this line of work and introduce MoRe, a reader-group-conditioned model designed to generate group-specific scanpaths.


\subsection{Group Differences in Eye Movements during Reading}
\label{sec:group_diff_section}

In the following subsection we discuss the differences in reading behaviour between the L1 neurotypical, L2 neurotypical and L1 dyslexic readers.

\subsubsection{Eye Movements of Readers with Dyslexia}
Dyslexia is a neurodevelopmental disorder `characterized by difficulties in word reading and/or spelling that involve accuracy, speed, or both and vary depending on the orthography'~\citep{IDA2025DefinitionDyslexia}.\footnote{The definition of dyslexia is still debated nowadays, see~\citet{inbook},~\citet{Snowling03072020}, and~\citet{Wolf2024DynamicDyslexia} for an extended discussion.} Although no specific biomarker for dyslexia has been identified, there is substantial evidence for group-level differences in brain structure and function in reading-related networks~\citep{paulesu1996developmental, dyslexia_brain_diff, dysl_brain_diff_2}, including perisylvian and occipito-temporal regions~\citep{neuro_basis} associated with language processing and visual word-form information integration. It has long been observed that the eye movements of readers with dyslexia differ systematically from those of neurotypical readers with the former characterised by prolonged first-pass reading and re-reading duration, differences in the number of fixations, fixation landing position, saccade count and amplitude, longer fixation durations~\citep{Schattka20102959, sampling_dyslexia, dysl_read_aloud, dysl_adults, hawelka}.

\subsubsection{Eye Movements of Non-Native Readers}
It has long been observed that reading behaviour differs between native and non-native readers, and varies systematically among L2 readers depending on proficiency level. Non-native readers exhibit longer total reading times, shorter saccades, lower skipping rates, and more fixations than native speakers~\citep{Cop2015EyeMovementPatterns, celer}. According to~\citet{geco} and~\citet{celer}, regression rates remain similar between the two groups. Regarding L2 proficiency, the word-skipping rate increases for short and high-frequency words as readers’ proficiency increases~\citep{Esteve2024}. Overall, higher-proficiency L2 readers show more L1-like eye-movement behaviour~\citep{L2_eyemovs}, with fewer and shorter fixations and less rereading~\citep{L2_reading}. In this study, we experiment with generating scanpaths for L1 and L2 readers, with and without accounting for L2 proficiency level.

\section{Problem Setting}
Let $\mathbf{w}=\langle w_1,\dots,w_{N_\mathbf{w}}\rangle$ be a sequence of words constituting the stimulus. Each sentence $\mathbf{w}$, from a set of sentences $\mathcal{W}$, is read by a subset of readers $\mathcal{R}_{\mathbf{w}}\subseteq\mathcal{R}$, where $\mathcal{R}$ denotes a set of all the readers in the dataset, resulting in a set of scanpaths $\mathcal{Y}=\left\{\mathbf{y}^{\mathbf{w},\mathit{r}}\;\middle|\;\mathbf{w}\in\mathcal{W},\;r\in\mathcal{R}_w\right\}$. A scanpath on a sentence $\mathbf{w}$ read by a reader $r$ is a variable-length sequence $\mathbf{y^{w,\mathit{r}}}=\langle y^{\mathbf{w},\mathit{r}}_1,\dots,y^{\mathbf{w},\mathit{r}}_{T_{\mathbf{w},\mathit{r}}}\rangle$, where each $y^{\mathbf{w},\mathit{r}}_t \in \{1,\dots,N_{\mathbf{w}}\}$ is the index of the word fixated at step $t$ (corresponding to the \(t\)-th fixation location). Let further  $\mathcal{G}=\{g_1,\ldots,g_F\}$ denote $F$ reader group labels. We then define $g^\mathit{r} \in \mathcal{G}$ as the group label of reader $r$. Given a dataset $\mathcal{D} =\left\{
\left(\mathbf{w}, g^r, \mathbf{y^{w,\mathit{r}}}\right)
\;\middle|\;
\mathbf{w} \in \mathcal{W},\;
r \in \mathcal{R}_\mathbf{w},\; g^\mathit{r} \in \mathcal{G}
\right\}$, our task is to learn parameters $\boldsymbol{\theta}$ of a conditional generative model by maximising the conditional likelihood of the observed scanpaths given the stimuli and reader groups:

\[
\mathcal{L}(\boldsymbol{\theta};\mathcal{D})
=\!\!\!\!\!\!\!
\prod_{(\mathbf{w},g^r,\mathbf{y}^{\mathbf{w},r})\in\mathcal{D}}
\prod_{t=1}^{T_{\mathbf{w},r}}
p_{\boldsymbol{\theta}}
\left(
y_t^{\mathbf{w},r}
\mid
\mathbf{y}_{<t}^{\mathbf{w},r},
\mathbf{w},
g^r
\right)
\] to autoregressively generate accurate scanpaths $\mathbf{y}$ for the representatives of different reader groups.

\begin{table*}[t]
\centering
\small
\setlength{\tabcolsep}{5pt}
\begin{tabular}{l|ccc|c|c|c|c|c}
\hline
\multicolumn{1}{c|}{Corpus} &
\multicolumn{3}{c|}{\# readers} &
\multicolumn{1}{c|}{\# sentences} &
\multicolumn{1}{c|}{Avg.\,sent.\,len.} &
\multicolumn{1}{c|}{Avg.\,scanpath len.} &
\multicolumn{1}{c|}{Max.\,sent.\,len.} &
\multicolumn{1}{c}{Max.\,scanpath len.\,} \\
\hline
 & L1 & L2 & Dys &  &  &  &  &  \\
\hline
CopCo & 28 & 10 & 19 & 2032 & 15.98 & 9.85 & 119 & 130 \\
CELER & 69 & 296 & 0 & 28548 & 11.25 & 27.14 & 100 & 259 \\
\hline
\end{tabular}
\caption{Descriptive statistics of the datasets used for training and evaluating the models. Sentence length is measured in \emph{number of words} and scanpath length in \emph{number of fixations}.}
\label{tab:corpus-stats}
\end{table*}

\section{Method}

\subsection{Eyettention}
\label{sec:eyetten}
Eyettention~\citep{eyettention}, based on which MoRe is built, is a state-of-the-art autoregressive generative model of eye movements in reading. It consists of two encoders: the Word-Sequence Encoder encodes the stimulus sequence of words $\mathbf{w}$ and produces $\bar{\mathbf{w}}$, a sequence of vector representations, one for each word in the stimulus; the Fixation-Sequence Encoder encodes the sequence of fixations $\mathbf{y_{<t}^{\mathbf{w},\mathit{r}}}$ generated up to the current generation step $t$ and produces a scanpath representation vector $\mathbf{z}_t$. These outputs are then aligned using a cross-attention mechanism, which uses the word-level representations $\bar{\mathbf{w}}$ as keys and values, and scanpath representation $\mathbf{z}_t$ as query $\mathbf{q}_t$ to produce a context vector $\mathbf{c}_t$. Together with the scanpath representation, the context is fed into a decoder (a sequence of feed-forward layers $\mathrm{Dec}_{l}$ with non-linear activations), $\mathrm{Dec}_{1}[\mathbf{z}_t\oplus\mathbf{c}_t]$. The decoder predicts a probability distribution over possible saccade ranges by generating the index of the word fixated next $y^{\mathbf{w},\mathit{r}}_{t}$. We use Eyettention as a reference method in this study.

\subsection{MoRe}
\label{routing_mechanisms}
Building on Eyettention, we introduce Mixture-of-Readers (MoRe), a reader-group-conditioned model for generating fixation sequences for different populations. To model systematic differences in reading behaviour across groups, we use the idea behind Mixture-of-Experts (MoE), an architecture in which each input is processed by a set of specialised subnetworks, referred to as experts~\citep{moe}. The architecture includes a routing mechanism $A$ that determines which experts process each input and how strongly each expert contributes to the layer's output. An advantage of MoE is that it allows experts to specialise in distinct input patterns, enabling the model to process heterogeneous data more flexibly than a dense network with a single shared set of parameters. Therefore, instead of mapping all the input through the same parameters of the network, we introduce a set of experts, each of which is expected to handle the input conditioned on the reader group (see Figure~\ref{fig:MoRe}).

To assign experts to each reader group, we consider two routing mechanisms. First, we conduct experiments with \textit{hard routing}, in which the expert for each reader group is selected deterministically based on the reader group label. We then explore \textit{soft routing}, in which a learned router assigns a probability to each expert and the input is processed by all experts. The layer's output is computed as a weighted sum of the experts' outputs, where each expert's contribution is weighted by the probability assigned by the router. To provide the router with information about the reader group in the soft-routing configuration, we learn an embedding $\mathbf{\bar{g}}_\mathit{f}$, $f \in 1,\dots, F$, for each of the $F$ reader groups. In the following we will refer to the group label embedding of a reader $r$ as $\mathbf{\bar{g}}^r$. This embedding is concatenated with the output of the preceding layer and provided as an additional input to the router. The number of experts equals the number of groups. Moreover, in each routing configuration  we introduce a shared expert. In this setting, the input is processed not only by the experts specialised for specific reader groups, but also by a shared expert whose output is added to the output of the routed expert or experts. The aim of this routing mechanism is to encourage the routed experts to focus on differences in reading behaviour between groups, while the shared expert captures similarities across groups. 

We apply the routing to different layers of the Eyettention model (see Sec.~\ref{routing_appendix} for a formalisation): the projection of the cross-attention query, referred to as \textit{query routing}, the layers of the decoder termed \textit{decoder routing}, or a combination of both called \textit{full routing}. In case full routing is applied,  the same type of routing is used in the different layers of the model, i.e., if hard routing is applied to the query projection the same is applied to the decoder.

\subsubsection{Routing in Different Layers of MoRe}
\label{routing_appendix}

\textbf{Query Routing}
Once a scanpath $\mathbf{y_{<t}}$ is generated up to a timestep $t$, it is processed through the Fixation-Sequence Encoder and used as a query $\mathbf{q}_t$ for the cross-attention mechanism. In Eyettention, the query is formed as a linear projection $\mathbf{M}$ of the last hidden state of the Fixation-Sequence-Encoder $\mathbf{z}_t$. In MoRe, instead of applying the same set of weights $\mathbf{M}$ to each input, we define $K$ expert projections $\mathbf{M}^{(k)}$, where $k$ is the expert index. In hard routing, we compute queries as $\mathbf{q}_t = \mathbf{q}_t^{(k)} = \mathbf{M}^{(k)} \mathbf{z}_t$ with the expert $\mathbf{M}^{(k)}$ being selected based on the group. In soft routing, the query is computed as a weighted sum of the expert outputs $\mathbf{q}_{t} = \sum_{k=1}^{K} \pi_{t}^{(k)} \mathbf{q}_{t}^{(k)}$, where $\pi_{t}$ is the probability from a distribution over the experts $\boldsymbol{\pi}_{t} = \mathrm{softmax}(A[\mathbf{z}_t\oplus \mathbf{\bar{g}}^r])$. In case a shared expert $\mathbf{M}^{(shared)}$ is used, the query is computed as $\mathbf{q}_t = \sum_{k=1}^{K} \pi_{t}^{(k)} \mathbf{q}_{t}^{(k)} + \mathbf{M}^{(shared)}\mathbf{z}_t$.

\textbf{Decoder Routing}
In Eyettention, the decoder update is computed with a single feed-forward block applied to the scanpath representation $\mathbf{z}_t$ and the cross-attention output $\mathbf{c}_t$. In MoRe configurations where decoder routing is applied, we replace the shared decoder networks with a set of MoE layers, where expert selection depends on the reader group. In the first decoder layer, the selected expert(s) processes the concatenation of the fixation representation $\mathbf{z}_t$, reader group embedding $\mathbf{\bar{g}^r}$ and the cross-attention context vector $\mathbf{c}_t$: $\mathbf{u}_{t, 1}^{(k)} = \mathrm{Dec}_{1}^{(k)}([\mathbf{c}_t \oplus \mathbf{z}_t \oplus \mathbf{\bar{g}^r}])$. In the subsequent decoder layers, the router takes the output of the preceding decoder layer as an input and passes it to the selected expert(s): $\mathbf{u}_{t,l}^{(k)} = \mathrm{Dec}_{l}^{(k)}([\mathbf{u}_{t,{l-1}}])$. Under hard routing, we deterministically select the expert corresponding to the reader-group label. Under soft routing, a learned router computes gating weights $\boldsymbol{\pi}_{t, l} = \mathrm{softmax}(A([\mathbf{u}_{t, {l-1}}\oplus \mathbf{\bar{g}}^r]))$ over experts. The decoder update is then formed as a weighted sum:
$\mathbf{u}_{t, l} = \sum_{k=1}^{K} \pi_{t, l}^{(k)} \mathbf{u}_{t, l}^{(k)}$.
In case a shared expert is used, the output of each decoder layer is computed as $\mathbf{u}_{t, l} \leftarrow \mathbf{u}_{t, l} + \mathbf{u}_{t, l}^{(\mathrm{shared})}$, with $\mathbf{u}_{t, l}^{(\mathrm{shared})} = \mathrm{Dec}_{l}^{(shared)}([\mathbf{u}_{t,{l-1}}])$. The same router is used for all the decoder layers.

\textbf{Full Routing}
In full routing settings we activate both query routing and decoder routing.
\section{Datasets}
For training and evaluating the MoRe model we used two publicly available eye-tracking-while-reading corpora, the Copenhagen Corpus of Eye Tracking Recordings from Natural Reading of Danish Texts (CopCo,~\citealp{CopCo}), which contains data from  L1 non-dyslexic, L1 dyslexic, and L2 non-dyslexic readers on Danish speech manuscripts, and the Corpus of Eye Movements in L1 and L2 English Reading (CELER,~\citealp{celer}), which contains data from L1 and L2 readers on sentences from the Wall Street Journal newswire.\footnote{For CopCo, we extracted eye movements at the sentence level and removed all eye movements associated with sentence re-reading.} 
Table~\ref{tab:corpus-stats} summarises key statistics for the two corpora.

\section{Experiments}
\label{sec:experiments}

We conduct experiments with MoRe following a fully crossed design with four factors being manipulated: the routing mechanism, the placement of MoE within the architecture, the composition of the training data, and the model size.

We train the model using four routing configurations: hard and soft routing, each with and without a shared expert (see Sec.~\ref{routing_mechanisms}). We also experiment with the application of MoE to decoder, query projection, or both (full routing), as discussed in Sec.~\ref{routing_appendix}.
We train Eyettention, described in Sec.~\ref{sec:eyetten}, as a reference model. We explore several training-data splits. For the CopCo dataset, we first train the models on all three reader groups: L1 readers with dyslexia, L1 readers without dyslexia, and L2 readers. Second, we train the models on two subsets, each consisting of two reader groups only: L1 readers with and without dyslexia, and L1 non-dyslexic and L2 readers. Removing the data from one of the groups allows us to investigate whether MoRe still achieves performance gains compared to Eyettention when the models are trained on fewer reader groups, and consequently fewer training instances. For the CELER dataset, we consider two groupings for MoRe: L1 and all L2 readers, irrespective of proficiency, and L1, high-proficiency L2, and low-proficiency L2 readers (divided according to Michigan Placement Test scores; \citealp{MPT_test}). We compare two-way routing with L1 and all L2 readers split into separate groups, and three-way routing with L1, high-proficiency L2, and low-proficiency L2 readers split into separate groups, to assess whether MoRe benefits from finer-grained reader categorisation. To determine whether MoRe can outperform the baseline under the same active-parameter budget as the baseline, in addition to the full-size MoRe models, we train a reduced-parameter version of each configuration. Specifically, the expert layers are designed such that the number of parameters activated for each input matches that of the corresponding layers in Eyettention. We also conduct an ablation study in which we remove the MoE layers from the architecture while retaining the reader group embeddings (see App.~\ref{sec:ablation} for the details).
We optimised the models using the Adam optimizer~\citep{kingma2015adam} with negative log-likelihood (NLL) loss. The details of the model training are provided in App.~\ref{sec:model_training}. The details on the technical setup are provided in App.~\ref{sec:tech_setup}.

\begin{table*}[t]
\centering
\small
\setlength{\tabcolsep}{4pt}
\begin{tabular}{ccccc|ccc}
\hline
\multicolumn{5}{c|}{Training Data} &
\multirow{2}{*}{\makecell{Best-performing\\MoRe Configuration}} &
\multirow{2}{*}{MoRe NLL $\downarrow$} &
\multirow{2}{*}{Eyettention NLL $\downarrow$} \\
\cline{1-5}
L1$_{\text{\textit{non-dyslexic}}}$ & L2 & L1$_{\text{\textit{dyslexic}}}$ & L2$_{\text{\textit{high}}}$ & L2$_{\text{\textit{low}}}$
& & & \\
\midrule

\multicolumn{5}{l|}{\textbf{CopCo}} & \multicolumn{3}{l}{} \\
\midrule
\multicolumn{5}{l|}{\textit{New Sentence}} & \multicolumn{3}{l}{} \\
\midrule

\checkmark & \checkmark & \checkmark & $\,\times\,$ & $\,\times\,$
& MoRe$_{\text{\textit{full-hard-shared}}}$
& $\mathbf{2.4366_{0.0084}^{\dagger}}$
& $2.5316_{0.0336}$ \\

\checkmark & $\,\times\,$ & \checkmark & $\,\times\,$ & $\,\times\,$
& MoRe$_{\text{\textit{full-hard-shared}}}$
& $\mathbf{2.4623_{0.0146}^{\dagger}}$
& $2.4875_{0.0179}$ \\

\checkmark & \checkmark & $\,\times\,$ & $\,\times\,$ & $\,\times\,$
& MoRe$_{\text{\textit{full-soft-shared}}}$
& $\mathbf{2.4871_{0.0158}^{\dagger}}$
& $2.5854_{0.0346}$ \\

\midrule
\multicolumn{5}{l|}{\textit{New Reader}} & \multicolumn{3}{l}{} \\
\midrule

\checkmark & \checkmark & \checkmark & $\,\times\,$ & $\,\times\,$
& MoRe$_{\text{\textit{decoder-soft-shared}}}$
& $\mathbf{2.4673_{0.0469}}$
& $2.4698_{0.0476}$ \\

\checkmark & $\,\times\,$ & \checkmark & $\,\times\,$ & $\,\times\,$
& MoRe$_{\text{\textit{full-soft-shared}}}$
& $\mathbf{2.4678_{0.0535}}$
& $2.4889_{0.0552}$ \\

\checkmark & \checkmark & $\,\times\,$ & $\,\times\,$ & $\,\times\,$
& MoRe$_{\text{\textit{decoder-soft-shared}}}$
& $\mathbf{2.5244_{0.0600}}$
& $2.5933_{0.0644}$ \\

\midrule
\multicolumn{5}{l|}{\textbf{CELER}} & \multicolumn{3}{l}{} \\
\midrule
\multicolumn{5}{l|}{\textit{New Sentence}} & \multicolumn{3}{l}{} \\
\midrule

\checkmark & \checkmark & $\,\times\,$ & $\,\times\,$ & $\,\times\,$
& MoRe$_{\text{\textit{full-hard-shared}}}$
& $\mathbf{1.9140_{0.012}^{\dagger}}$
& $1.9388_{0.012}$ \\

\checkmark & $\,\times\,$ & $\,\times\,$ & \checkmark & \checkmark
& MoRe$_{\text{\textit{full-soft-shared}}}$
& $\mathbf{1.9071_{0.014}^{\dagger}}$
& $1.9388_{0.012}$ \\

\midrule
\multicolumn{5}{l|}{\textit{New Reader}} & \multicolumn{3}{l}{} \\
\midrule

\checkmark & \checkmark & $\,\times\,$ & $\,\times\,$ & $\,\times\,$
& MoRe$_{\text{\textit{decoder-hard-shared}}}$
& $\mathbf{1.8892_{0.005}^{\dagger}}$
& $1.9153_{0.007}$ \\

\checkmark & $\,\times\,$ & $\,\times\,$ & \checkmark & \checkmark
& MoRe$_{\text{\textit{full-soft-shared}}}$
& $\mathbf{1.8823_{0.014}^{\dagger}}$
& $1.9233_{0.015}$ \\

\hline
\end{tabular}
\caption{
Results on the CopCo and CELER datasets in the \textit{New Sentence} and \textit{New Reader} evaluation settings. For each dataset, evaluation split, and reader-group configuration, we report the overall NLL of Eyettention and the best-performing full parameter MoRe configuration, selected according to the lowest overall NLL. Values are mean NLL across five folds, with standard error in the subscript. Bold marks the lower NLL in each row, the dagger ${\dagger}$ indicates models significantly better than the baseline (paired $t$-test, $p < 0.05$).}
\label{tab:results_best_models}
\end{table*}

\subsection{Evaluation Procedure}
We evaluate the MoRe configurations described in Sec.~\ref{sec:experiments} as well as the reference method in several ways. First, we assess their overall predictive performance. Second, we analyse whether the model preserves scanpath-level variability both between reader groups and within each group. Third, following~\citet{scandl}, we investigate whether the model mimics established psycholinguistic phenomena observed in humans. 

For all types of analysis, we evaluate the model on held-out data in two settings: first, we analyse the model's ability to generate scanpaths for sentences it has not seen during training read by known readers (\textit{New Sentence} test setting); second, we investigate the model's ability to generalise to new readers, i.e., to generate scanpaths for readers from whom no scanpaths were included in the training (\textit{New Reader} test setting). All model configurations were trained and evaluated using identical five cross-validation folds.

\subsubsection{Overall Model Performance}
We first evaluate the models using NLL, which measures the probability a model assigns to the observed human scanpaths. At each prediction step, the model is conditioned on the stimulus sentence and the preceding ground-truth fixations. NLL is computed from the probability assigned by the model to the ground-truth next fixation index. We also evaluate the models using Normalized Levenshtein Distance (NLD). See App.~\ref{sec:nll} and~\ref{sec:nld} for more details.

\subsubsection{Differences between and within Reader Groups}

Moreover, we measure if the models capture differences in scanpath behaviour across reader groups while preserving variability among readers within each group. Previous psycholinguistic research has examined differences in reading behaviour between groups by predominantly relying on aggregated reading measures (see Sec.~\ref{sec:group_diff_section}). In this work, we explore the differences in human reading patterns on the level of scanpaths, which offer a more fine-grained representation of the reading process and may capture variation that remains invisible at the aggregate level. For this we use a metric from psycholinguistic eye-tracking research, ScaSim~\citep{scasim}. It quantifies scanpath similarity by aligning two fixation sequences and comparing their spatial and temporal characteristics~\footnote{Since the models only predict fixation locations, fixation durations are not included in the ScaSim computation.} (see App.~\ref{scasim_info} for  details). For the within-group comparison, we compute ScaSim for every unique pair of scanpaths from the same reader group and sentence. For the between-group comparison, we compute ScaSim for every cross-group pair of scanpaths for the same sentence. In both cases, we then average the scores across pairwise comparisons and test sentences (see App.~\ref{withindiff} and~\ref{betweendiff} for the formalization). 

\begin{figure}
    \centering
    \includegraphics[width=\linewidth]{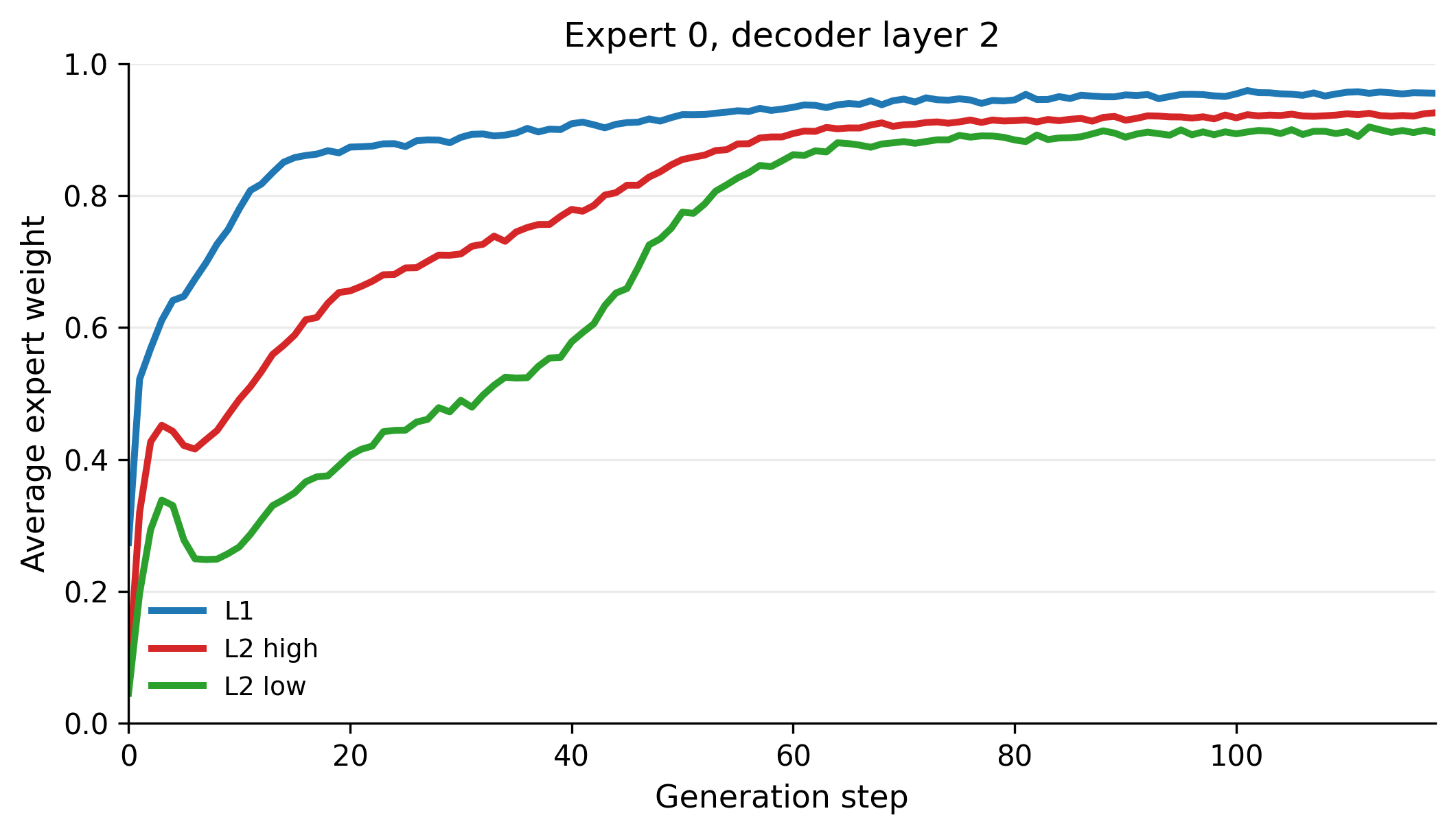}
    \caption{Visualisation of the average weight assigned to a decoder expert across generation steps, shown separately for each reader group from CELER.}
    \label{fig:plot_generation_steps}
\end{figure}

\subsubsection{Models' Capacity to Emulate Psycholinguistic Phenomena}
\label{psycho_analysis}

We evaluate if the MoRe model emulates well established psycholinguistic phenomena observed in humans with word-length, surprisal and lexical frequency (z-scored) as predictors of reading measures using generalized linear mixed models (for the model specification see App.~\ref{sec:linear_mixed_model}). We model first-pass regression rate and skipping rate using a logistic regression, and first-pass fixation counts and total fixation counts using a Poisson regression (for the definitions of reading measures see Table~\ref{tab:reading_measures}).

\begin{figure*}
    \centering
    \includegraphics[width=\linewidth]{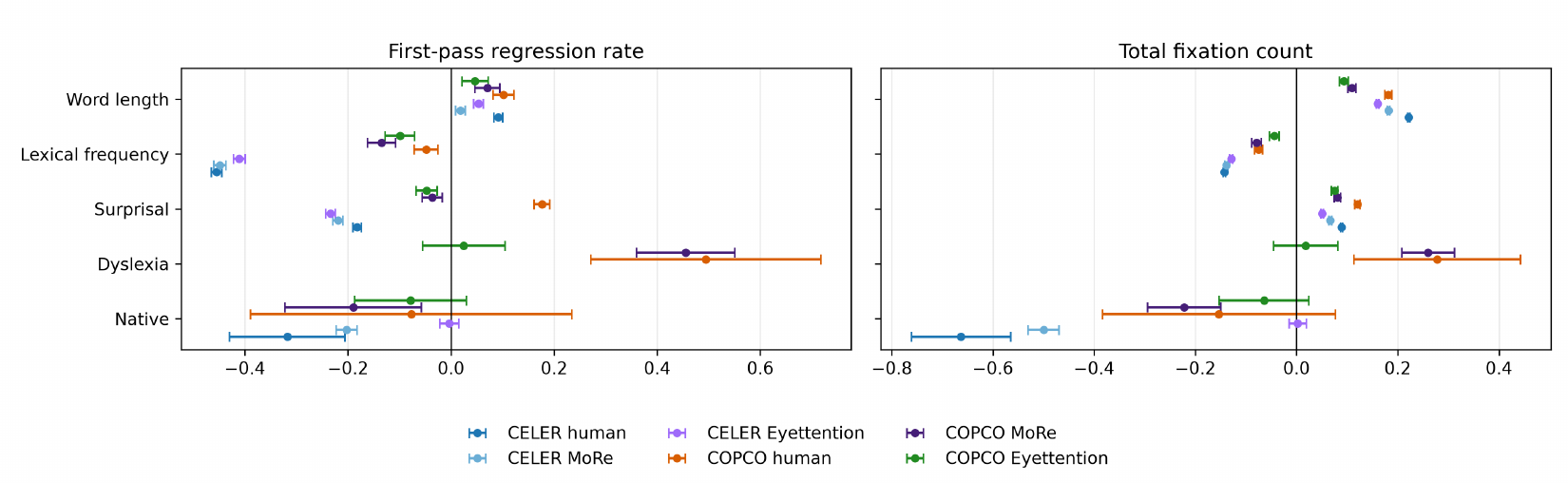}
    \caption{Fixed-effect estimates for human and
  synthetic reading behaviour on CELER and CopCo, predicted in the \textit{New Reader} settings. 
  Points show fitted coefficients from generalized linear
  mixed models predicting first-pass regression rate and total fixation count.
  Error bars indicate 95\% confidence intervals.
  Predictors include z-scored word length, lexical frequency,
  surprisal, whether the reader is affected by dyslexia, and whether the reader is a native speaker of the stimulus' language,
  with reader-specific and sentence-specific random intercepts.}
    \label{fig:psycho_analysis}
\end{figure*}




\subsection{Results}

\subsubsection{Overall Model Performance}

Table~\ref{tab:results_best_models} reports the best-performing MoRe configurations on CopCo and CELER under the \textit{New Sentence} and \textit{New Reader} settings. Overall, the best configurations use hard or soft routing with a shared expert, applied either to the decoder alone or to both the query projection and decoder (see Tab.~\ref{tab:copco_new_sentence_all_configs}--\ref{tab:celer_new_reader_all_configs} for the full set of results). For CELER, subdividing L2 readers into high- and low-proficiency groups and routing the two subgroups separately leads to better performance than treating L2 readers as a homogeneous group. MoRe's performance gains are observed when the models are trained with a reduced parameter budget, although the improvements are smaller (see Tab.~\ref{tab:copco_new_sentence_reduced_all_configs}--\ref{tab:copco_new_reader_reduced_all_configs} for the full set of  results). Under the reduced-parameter setting, the best configurations use either hard or soft query routing with a shared expert, or full hard routing.

\begin{figure*}[ht]
    \centering
    \includegraphics[width=\linewidth]{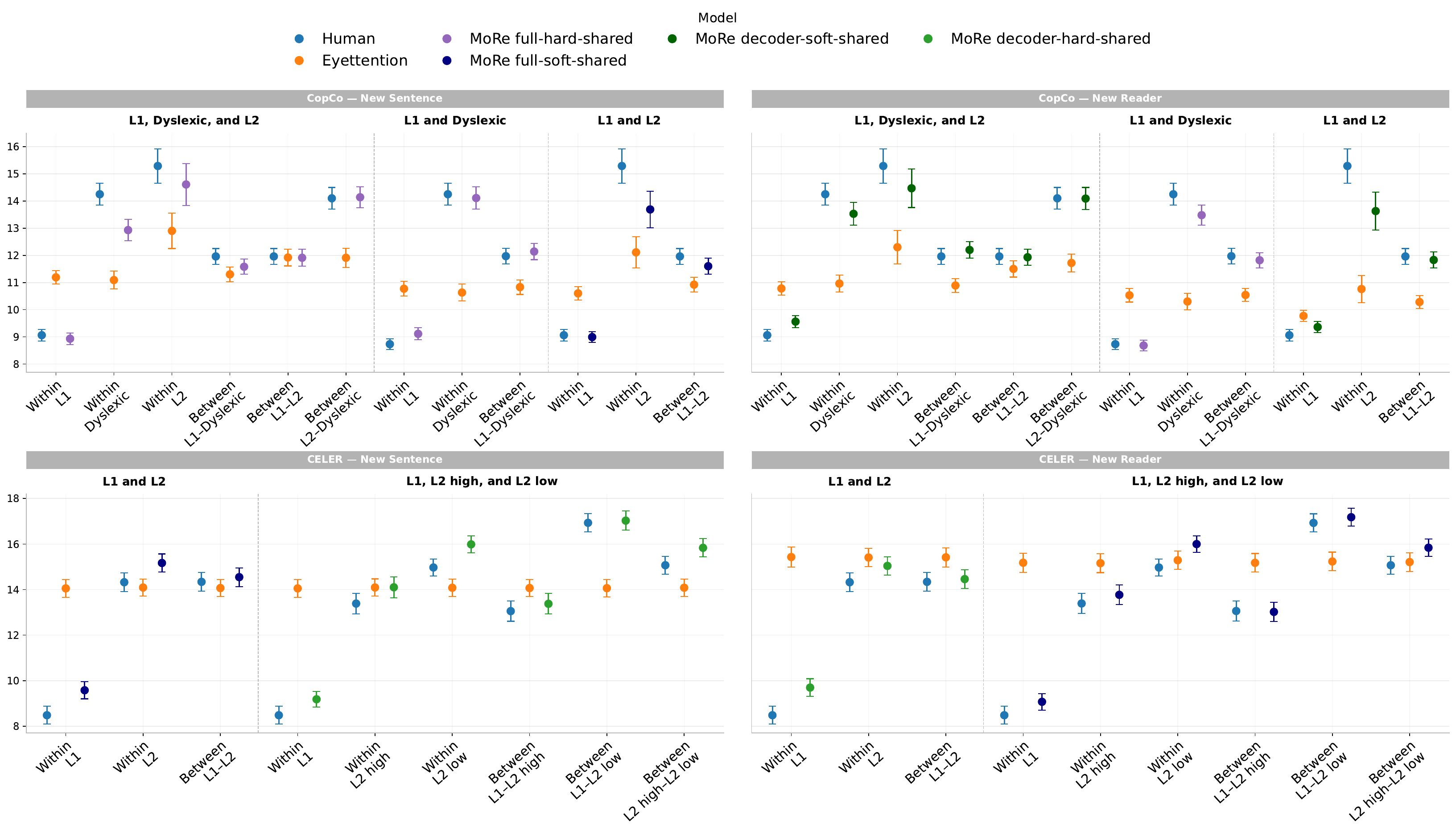}
    \caption{Within- and between-group ScaSim distances for human and model-generated scanpaths on CopCo and CELER under the \textit{New Sentence} and \textit{New Reader} evaluation settings. Error bars indicate standard errors across sentences. The values closer to Human indicate better results.}
    \label{fig:within_between_scasim}
\end{figure*}

\subsubsection{Differences between and within Reader Groups}
As demonstrated in Fig.~\ref{fig:within_between_scasim}, in addition to achieving better predictive performance, MoRe preserves the within-group variability and between-group differences observed in human scanpaths. Across all training-data configurations and both the new-sentence and new-reader splits, the variability of MoRe-generated scanpaths follows the pattern observed in the human data: reader groups with lower or higher within-group variability in human scanpaths also exhibit correspondingly lower or higher variability in the generated scanpaths. Eyettention, by contrast, produces a similar degree of within-group variability across reader groups, which is expected since its architecture is not designed to take into account any group-specific label. See Tab.~\ref{tab:CopCo_scasim_group_comparison_combined}--\ref{tab:celer_scasim_group_comparison_reduced} for the full set of results.

\subsubsection{Models' Capacity to Emulate Psycholinguistic Phenomena}
As demonstrated in Fig.~\ref{fig:psycho_analysis}, MoRe emulates the observed psycholinguistic phenomena with fixed-effect estimates, and consistently matches the direction and magnitude of the human effect across CELER and CopCo better than the baseline. This holds for both early (first-pass regression rate) and late (total fixation count) pass reading measures. A highly similar pattern is observed  in the other analysed reading measures (see App.~\ref{sec:results_lmms} for the full set of results). 

\subsection{Model Inspection}

To examine whether the experts specialise according to reader group, we analyse the weights assigned by the router(s) to each expert at test time for the best-performing MoRe configurations. We analyse expert selection from two perspectives. First, for each reader group, we compute the average routing weight assigned to the dominant expert across all generation steps. Second, we visually inspect how the expert weights change depending on the proportion of the scanpath that has already been generated. Fig.~\ref{fig:plot_generation_steps} shows a representative example, the remaining plots are provided in the accompanying repository. This analysis helps us determine whether expert choice is primarily determined by the reader-group label or whether it also depends on the characteristics of the previously generated part of the scanpath. 

Across most MoRe configurations, all reader groups share the same dominant expert, although the routing weights assigned to this expert vary across groups (see Tab.~\ref{tab:celer_new_reader_l1_l2_decoder_soft_shared_dominant_experts_all_folds}--\ref{tab:CopCo_new_text_non_dyslexic_full_soft_shared_dominant_experts_all_folds} for the exact routing-weight values). When a reader group has a different dominant expert, the difference in routing weights is usually small and occurs primarily in the deeper decoder layers. Query routing produces more peaked expert-weight distributions, often concentrating most probability mass on a single expert while assigning little weight to the remaining ones. In the decoder, two-way routing generally assigns higher weights to the dominant expert, whereas three-way routing more often leaves one expert nearly unused, likely due to probability being distributed across more experts. For CELER, the routing-weight distributions of L1 readers are generally more similar to those of high-proficiency L2 readers than to those of low-proficiency L2 readers in both the \textit{New Sentence} and \textit{New Reader} settings. When one group has a distinct dominant expert, this is most often the L1 group, less often the low-proficiency L2 group, and almost never the high-proficiency L2 group. For CopCo, no comparable pattern is consistently observed.

The expert weights depend on the generation step in both CopCo and CELER. The largest change is usually observed between the first generation step, at which routing depends only on the reader-group label, and step 5, by which point the generated part of the scanpath begins to influence routing. In CopCo, the expert weights remain largely stable after step 20. In CELER, the weights continue to vary until generation steps 40--60, after which they also become stable for most scanpaths. This difference may be attributed to the higher proportion of long scanpaths in CELER.

    

\section{Discussion}
The results show that MoRe outperforms the Eyettention baseline across both datasets and evaluation settings, including when trained on less data. Reduced-parameter configurations also retain these performance gains while matching Eyettention’s active parameter budget and better preserving scanpath variability. Further gains are obtained by using finer-grained reader groups, such as separating L2 readers by proficiency, and by including a shared expert, which may capture patterns common across groups while allowing routed experts to model group-specific differences. The psycholinguistic analysis further shows that MoRe reproduces the direction and magnitude of established effects of word length, lexical frequency, and surprisal on reading behaviour better than Eyettention. The scanpath-variability analyses demonstrate that MoRe closely preserves the within-group variability and between-group differences observed in human scanpaths, rather than approximating the scanpaths of an average reader. Preserving such group-specific variation may support applications that require population-specific synthetic gaze data, including cognitively enhanced NLP when group-specific adaptation is needed and psycholinguistic research, where synthetic eye-tracking data can be used for statistical power estimation. The latter application is currently constrained because, as recent work has suggested, current generative models of eye movements during reading produce overly homogeneous scanpaths that may not be suitable for statistical power estimation, which is sensitive to variability in the data~\citep{eyettention_2}. MoRe helps overcome this limitation and makes the use of synthetic data for statistical power estimation more feasible.

\section{Conclusion}
In this work, we introduced MoRe, a generative model of eye movements during reading that predicts reader-group-conditioned fixation sequences. In addition to achieving better predictive performance, MoRe addresses a limitation of existing models~\citep{scandl,eyettention_2} by more closely preserving within-group variability and between-group differences in scanpaths.

\section{Limitations}

One limitation of our work is that MoRe captures only the spatial dynamics of human reading: it predicts fixation locations but not fixation durations. This is particularly relevant because durational measures exhibit some of the largest differences between readers with and without dyslexia. In particular, \citet{sampling_dyslexia} reported that first-run dwell time showed the largest group-level effect among the local eye-movement measures examined. We leave the prediction of fixation durations for different reader groups to future work.

Another limitation of this study is that we use the hyperparameters of the original Eyettention model rather than tuning them separately for MoRe.

\section{Ethical Considerations}

As human eye-tracking-while-reading data were used in our research, ethical considerations must be taken into account. The CopCo dataset used in this study was obtained from an open-access repository. The CELER dataset was obtained from the owners upon request. In both data collections, written consent was obtained from the participants before the experiments. Both datasets were anonymised prior to their release. Nevertheless, anonymisation does not eliminate all privacy risks. Previous research has shown that eye-tracking data collected during reading can function as a biometric signal, potentially enabling the identification of individual readers~\citep{deep_eyedent, deep_eyedentification, data_privacy, MAKOWSKI20201348, read_comp}. The research presented in this work is a step forward towards reducing this risk, as synthetic data does not carry the privacy risks associated with the human data and can be used to replace the real data in some applications.

\section{Use of AI Assistants}
AI assistants were used to improve the writing, particularly to reformulate some sentences to improve clarity. They were also used for code debugging. 

\section{Acknowledgements}
This work was partially funded by the Digital Society Initiative at the University of Zurich via a PhD-scholarship granted to Anna Bondar, and the Swiss National Science Foundation under grant IZCOZ0\_220330 (EyeNLG, PI: Lena Jäger). It was furthermore supported by the European Cooperation in Science and Technology (COST) under COST Action CA21131 (MultiplEYE).

\bibliography{custom}

\appendix

\begin{table*}[t]
    \centering
    \begin{tabularx}{\textwidth}{l|X}
        Reading Measure & Definition \\
        \hline
        First-pass regression rate &
        1 if a regression was initiated from a word when that word was visited for the first time, otherwise 0 \\
        
        Skipping rate &
        1 if the word was skipped when encountered during first-pass reading \\
        
        First-pass fixation counts &
        Number of consecutive fixations on a word during its first visit \\
        
        Total fixation counts &
        Total number of fixations on a word over the entire scanpath \\
    \end{tabularx}
    \caption{Definitions for the reading measures used in the psycholinguistic analysis.}
    \label{tab:reading_measures}
\end{table*}

\section{Model Training}
\label{sec:model_training}
All models were trained for a maximum of 1000 epochs using a batch size of 256 and a learning rate of 0.001. Gradient clipping was applied with a maximum gradient norm of 10. Early stopping was applied with a patience of 20 epochs, and the checkpoint with the best validation performance was retained for evaluation on the test data.
We trained and evaluated the models using five-fold cross-validation, in each fold, 20\% of
sentences/readers were held out for testing, and the remaining 80\% were split again into 64\% training and 16\% validation data. 

\section{Technical Setup}
\label{sec:tech_setup}
The models were trained on four NVIDIA GeForce RTX 4090 GPUs. Training one MoRe configuration on CopCo on one GPU takes approximately one hour, training the model on CELER takes approximately five hours.  Regarding the size of the models, Eyettention has approximately 3.37\,M trainable parameters. Depending on the routing configuration, full-parameter MoRe has approximately 4.27\,M--5.62\,M trainable parameters, while  the reduced-parameter MoRe variants have approximately 3.37\,M--4.34\,M trainable parameters (the number of active parameters for each input matches the parameter count in Eyettention). 

\section{Ablation experiments}
\label{sec:ablation}
To further investigate the contribution of the MoE layers to the model's predictive performance, we conduct an ablation study in which we remove the MoE layers while retaining the reader group embeddings. This allows us to assess whether incorporating reader group information into Eyettention through embeddings alone is sufficient or whether the MoE mechanism provides additional benefits. The results presented in Table~\ref{tab:abl} demonstrate that MoRe outperforms Eyettention augmented with reader group embeddings.

Additionally, we conduct a second ablation study to investigate whether accounting for dyslexia severity improves the prediction of scanpaths of dyslexic readers. Specifically, we divide dyslexic readers from the CopCo dataset into two subgroups based on their pseudohomophone scores (high vs.\ low). This finer-grained reader grouping leads to a slight improvement in predictive performance in the New Sentence setting but leads to a decrease in performance in the New Reader setting.

\section{Generalized Linear Mixed Models}
\label{sec:linear_mixed_model}

To conduct the psycholinguistic analysis described in Sec.~\ref{psycho_analysis}, we construct generalized linear mixed models with the reading measures $o$ as dependent variables and the outlined psycholinguistic features as predictors: 

\[
\begin{aligned}
o_{w,r} = \operatorname{link}^{-1}\!\bigl(
&\beta_0 + \beta_{0,r} + \beta_{0,\mathbf{w}} \\
&{}+ \beta_1\,\mathrm{wl}_w
 + \beta_2\,\mathrm{fr}_w
 + \beta_3\,\mathrm{surp}_w \\
&{}+ \beta_4\,\mathrm{dysl}_r
 + \beta_5\,\mathrm{native}_r
\bigr),
\end{aligned}
\]

with $\beta_0$ denoting the global intercept, $\beta_{0,r}$ a reader specific intercept, and $\beta_{0, \mathbf{w}}$ a sentence specific intercept. The $\mathrm{dysl}$ and $\mathrm{native}$ variables mean dyslexic or non-dyslexic, native or non-native characteristics of the reader respectively. The $\mathrm{wl}$, $\mathrm{fr}$, $\mathrm{surp}$ variables refer to word length, lexical frequency and surprisal respectively. $\mathrm{link}(\cdot)$ refers to the linking function: for binary reading measures we fit a logistic regression with a logit link, for count-based measures we use Poisson regression with a log link function. The predictor specifying if the reader was diagnosed with dyslexia was used only for fitting the models on CopCo, as none of the readers from the CELER dataset were dyslexic.

We obtain lexical-frequency estimates using the Python library \texttt{wordfreq}~\citep{robyn_speer_2022_7199437}. We extract surprisal estimates from language models, using \texttt{gpt2-small-danish}~\citep{madsen2023gpt2danish} for Danish and GPT-2~\citep{Radford2019LanguageMA} for English. We make the scripts used for the annotations and the statistical analysis available in the accompanying repository.

\section{Evaluation Metrics}
In this section we provide details on the evaluation metrics used to assess the performance of the models.

\subsection{Negative Log-Likelihood}
\label{sec:nll}
We evaluate the models using negative log-likelihood (NLL), which
measures the probability assigned by the model to the observed human
scanpaths. At each prediction step \(t\), the model is conditioned on
the stimulus sentence \(\mathbf{w}\), the reader-group label \(g^r\) (for MoRe models only),
and the preceding ground-truth fixation indices
\(\mathbf{y}^{\mathbf{w},\mathit{r}}_{<t}\). The NLL is computed from the
probability assigned to the ground-truth next fixation
\(y^{\mathbf{w},\mathit{r}}_t\).

For a test dataset \(\mathcal{D}_{\mathrm{test}}\), the mean NLL is
computed as
\[
\begin{aligned}
\operatorname{NLL}(\boldsymbol{\theta})
=
&-\frac{1}{|\mathcal{D}_{\mathrm{test}}|}
\sum_{(\mathbf{w},g^\mathit{r},\mathbf{y}^{\mathbf{w},\mathit{r}})
\in\mathcal{D}_{\mathrm{test}}}
\frac{1}{T_{\mathbf{w},\mathit{r}}}
\\
&\quad\times
\sum_{t=1}^{T_{\mathbf{w},\mathit{r}}}
\log
p_{\boldsymbol{\theta}}
\left(
y^{\mathbf{w},\mathit{r}}_{t}
\mid
\mathbf{y}^{\mathbf{w},\mathit{r}}_{<t},
\mathbf{w},
g^\mathit{r}
\right).
\end{aligned}
\]
where \(T_{\mathbf{w},\mathit{r}}\) denotes the length of the scanpath produced
by reader \(r\) for sentence \(\mathbf{w}\), and
\[
\mathbf{y}^{\mathbf{w},\mathit{r}}_{<t}
=
\left\langle
y^{\mathbf{w},\mathit{r}}_{1},\ldots,
y^{\mathbf{w},\mathit{r}}_{t-1}
\right\rangle
\]
denotes the sequence of preceding ground-truth fixation indices.
Lower NLL values indicate that the model assigns higher probability to
the observed human scanpaths and, therefore, achieves better predictive
performance.

\subsection{Normalized Levenshtein Distance}
\label{sec:nld}
We additionally evaluate the predictive performance of the models using Normalized Levenshtein Distance (NLD), which quantifies the dissimilarity between generated and ground-truth scanpaths. Following~\citet{eyettention}, we compute the Levenshtein distance between the generated and ground-truth sequences of fixated word indices and normalize it by the length of the longer sequence. NLD ranges from 0 to 1, with lower values indicating greater similarity between the scanpaths.

\subsection{ScaSim}
\label{scasim_info}
We additionally quantify the dissimilarity between the scanpaths using
ScaSim~\citep{scasim}. ScaSim first aligns the fixation
sequences using the Needleman--Wunsch algorithm~\citep{NEEDLEMAN1970443}, by introducing null fixations or deletions, and then computes the
dissimilarity between each pair of aligned fixations. ScaSim is computed based on fixation horizontal and vertical coordinates
and fixation durations. Let \(h^{\mathbf{w},\mathit{r}}_t\) and
\(v^{\mathbf{w},\mathit{r}}_t\) denote the \(t\)-th fixation horizontal and
vertical coordinate respectively, let \(dur^{\mathbf{w},\mathit{r}}_t\) denote its duration. The models in our study predict word indices rather than the horizontal and vertical coordinates or durations of fixations. We, therefore, set all fixation durations to a constant value of 1. For the scanpaths in the CopCo dataset, we first map each predicted word index $y^{\mathbf{w},\mathit{r}}_t$ to the corresponding word-level coordinates from the dataset: $\bar{y}^{\mathbf{w},\mathit{r}}_t =\left(
h^{\mathbf{w},\mathit{r}}_{t},\,
v^{\mathbf{w},\mathit{r}}_{t},\,
dur^{\mathbf{w},\mathit{r}}_t
\right)$. For scanpaths in the CELER dataset, we follow~\citet{scandl2} and compute ScaSim directly from the word indices, treating them as horizontal coordinates and setting the vertical coordinates to a constant value. We adopt this approach because the original eye-tracking data were recorded using different presentation setups. Given two scanpaths $\mathbf{\bar{y}}^{\mathbf{w},r_i}$ and $\mathbf{\bar{y}}^{\mathbf{w},\mathit{r_j}}$:

\[
\mathbf{\bar{y}}^{\mathbf{w},r_i}
=
\left\langle
\left(
h^{\mathbf{w},\mathit{r_i}}_{t},\,
v^{\mathbf{w},\mathit{r_i}}_{t},\,
dur^{\mathbf{w},\mathit{r_i}}_t
\right)
\right\rangle_{t=1}^{L}
\]

and

\[
\mathbf{\bar{y}}^{\mathbf{w},\mathit{r_j}}
=
\left\langle
\left(
h^{\mathbf{w},\mathit{r_j}}_{t},\,
v^{\mathbf{w},\mathit{r_j}}_{t},\,
dur^{\mathbf{w},\mathit{r_j}}_t
\right)
\right\rangle_{t=1}^{B}\]

ScaSim is computed as a sum of differences between fixations in
scanpaths \(\mathbf{\bar{y}}^{\mathbf{w},\mathit{r_i}}\) and
\(\mathbf{\bar{y}}^{\mathbf{w},\mathit{r_j}}\), after they are aligned, as:

\[
\text{ScaSim}
\left(
\mathbf{\bar{y}}^{\mathbf{w},\mathit{r_i}},
\mathbf{\bar{y}}^{\mathbf{w},\mathit{r_j}}
\right)
=
\sum_{t=1}^{T_{\mathbf{w},\mathit{r_{i,j}}}}
\text{d}
\left(
\bar{y}^{\mathbf{w},\mathit{r_i}}_t,
\bar{y}^{\mathbf{w},\mathit{r_j}}_t
\right),
\]

where \(T\) denotes the number of fixations in each of the scanpaths
after they are aligned. The difference between two fixations is
computed as:

\begin{flushleft}
\(\displaystyle
\begin{aligned}
&\text{d}(\bar{y}^{\mathbf{w},\mathit{r_i}}_t, \bar{y}^{\mathbf{w},\mathit{r_j}}_t)
=
|dur^{\mathbf{w},\mathit{r_i}}_t-dur^{\mathbf{w},\mathit{r_j}}_t|
\\
&\times
m^{distance(\bar{y}^{\mathbf{w},\mathit{r_i}}_t, \bar{y}^{\mathbf{w},\mathit{r_j}}_t)}
+
(dur^{\mathbf{w},\mathit{r_i}}_t+dur^{\mathbf{w},\mathit{r_j}}_t)
\\
&\times
(1-m^{distance(\bar{y}^{\mathbf{w},\mathit{r_i}}_t, \bar{y}^{\mathbf{w},\mathit{r_j}}_t)}),
\end{aligned}
\)
\end{flushleft}

where \(m=0.83\) is the base of an exponential function approximating
the decline in visual acuity from the fovea towards the periphery, and

\[
distance
\left(
\bar{y}^{\mathbf{w},\mathit{r_i}}_t,
\bar{y}^{\mathbf{w},\mathit{r_j}}_t
\right)
\]

is a Euclidean distance between spatial coordinates of fixations

\[
\begin{aligned}
&distance
\left(
\bar{y}^{\mathbf{w},\mathit{r_i}}_t,
\bar{y}^{\mathbf{w},\mathit{r_j}}_t
\right)
\\
&\quad=
\sqrt{
\left(
h^{\mathbf{w},\mathit{r_i}}_t-h^{\mathbf{w},\mathit{r_j}}_t
\right)^2
+
\left(
v^{\mathbf{w},\mathit{r_i}}_t-v^{\mathbf{w},\mathit{r_j}}_t
\right)^2
}.
\end{aligned}
\]

\subsubsection{Comparison of Scanpaths Within Groups}
\label{withindiff}
For within-group comparisons we compute the distances between the scanpaths of the readers from the same group. Let \(\tilde{\mathcal{Y}}_{\mathbf{w},g_f}\) denote the set of scanpaths for sentence $\mathbf{w}$ and reader group \(g_\mathit{f}\) and let \(\mathcal{W}_{g_{f}}\) denote the set of sentences for which scanpaths are available for the group \(g_f\). Given the ScaSim function \(s(\cdot,\cdot)\), described above, the within-group score for group \(g_f\) is computed as:

\[
\mathrm{s}(g_f)\!
=\!\!
\frac{1}{|\mathcal{W}_{g_f}|}\!
\sum_{\mathbf{w} \in \mathcal{W}_{g_{f}}}\!\!
\frac{
2\displaystyle\sum_{i<j}
s\!\left(
\mathbf{y}^{\mathbf{w},\mathit{r_i}},
\mathbf{y}^{\mathbf{w},\mathit{r_j}}
\right)
}{
|\tilde{\mathcal{Y}}_{\mathbf{w},g_f}|
\left(|\tilde{\mathcal{Y}}_{\mathbf{w},g_f}|-1\right)
}.
\]

\subsubsection{Comparison of Scanpaths Between Groups} 
\label{betweendiff}
Similarly to the within-group comparison, the between-group score for two reader groups \(g_\mathit{f},\) and \(g_\mathit{\bar{f}}\) is computed as:

\[
\begin{aligned}
&\mathrm{s}(g_\mathit{f},
g_\mathit{\bar{f}})
=
\frac{1}{|\mathcal{W}_{g_\mathit{f},
g_\mathit{\bar{f}}}|}
\times
\sum_{\mathbf{w}\in\mathcal{W}_{g_\mathit{f},
g_\mathit{\bar{f}}}}
\frac{1}{
|\tilde{\mathcal{Y}}_{\mathbf{w},g_{\mathit{f}}}|
|\tilde{\mathcal{Y}}_{\mathbf{w},g_{\mathit{\bar{f}}}}|
}
\\
&\times
\sum_{\mathbf{y}^{\mathbf{w},r_i}
      \in\tilde{\mathcal{Y}}_{\mathbf{w},g_{\mathit{f}}}}
\sum_{\mathbf{y}^{\mathbf{w},r_j}
      \in\tilde{\mathcal{Y}}_{\mathbf{w},g_{\mathit{\bar{f}}}}}
s\!\left(
\mathbf{\bar{y}}^{\mathbf{w},r_i},
\mathbf{\bar{y}}^{\mathbf{w},r_j}
\right).
\end{aligned}
\]
where \(\mathcal{W}_{g_\mathit{f},
g_\mathit{\bar{f}}}\) denotes the set of test sentences for which scanpaths are available for both groups.

\section{Full Set of Results}

In this section we present the full set of results for the MoRe and Eyettention model configurations in terms of overall predictive performance, emulating the within and between reader-group differences observed in the human scanpaths, as well as their ability to mimic psycholinguistic phenomena observed in humans. 

\subsection{Model Predictive Performance}

Tables~\ref{tab:copco_new_sentence_all_configs}--\ref{tab:celer_new_reader_all_configs} report the predictive performance of Eyettention and all full parameter MoRe configurations across the CopCo and CELER datasets, training-data configurations, and evaluation settings.  Tables~\ref{tab:copco_new_sentence_reduced_all_configs}--\ref{tab:copco_new_reader_reduced_all_configs} present the corresponding results for the reduced-parameter MoRe configurations, whose active parameter budgets are matched to those of Eyettention. In Table~\ref{tab:abl} we report the results of an ablation study in which the MoE layers were removed from the model. We additionally investigate the effect of sentence length on predictive performance. For the longest 10\% of sentences, NLD is approximately 20\% higher than the overall NLD, indicating lower predictive performance on longer sentences.

\begin{table*}[th]
\centering
\small
\begin{tabular}{l|ccc|cccc}
\hline
\multicolumn{1}{c|}{Model} &
\multicolumn{3}{c|}{Training Data} &
\multicolumn{4}{c}{Test Data} \\
\cline{2-8}
\multicolumn{1}{c|}{} &
L1 & L2 & Dyslexic &
L1 & L2 & Dyslexic & all \\
\hline

Eyettention
& \checkmark & \checkmark & \checkmark
& $2.5516_{0.043}$ & $2.5076_{0.0311}$ & $2.5150_{0.0200}$ & $2.5316_{0.0336}$ \\

MoRe$_{\text{\textit{query-hard}}}$
& \checkmark & \checkmark & \checkmark
& $2.4580_{0.0146}$ & $2.4640_{0.0245}$ & $2.4657_{0.0133}$ & $2.4614_{0.0134}$ \\

MoRe$_{\text{\textit{query-soft}}}$
& \checkmark & \checkmark & \checkmark
& $2.4871_{0.0306}$ & $2.4773_{0.0239}$ & $2.4752_{0.0093}$ & $2.4815_{0.0191}$ \\

MoRe$_{\text{\textit{query-hard-shared}}}$
& \checkmark & \checkmark & \checkmark
& $2.4520_{0.0132}$ & $2.4613_{0.0146}$ & $2.4659_{0.0119}$ & $2.4579_{0.0103}$ \\

MoRe$_{\text{\textit{query-soft-shared}}}$
& \checkmark & \checkmark & \checkmark
& $2.4881_{0.0253}$ & $2.4846_{0.0255}$ & $2.4851_{0.0234}$ & $2.4856_{0.0153}$ \\

MoRe$_{\text{\textit{decoder-hard}}}$
& \checkmark & \checkmark & \checkmark
& $2.4532_{0.0163}$ & $2.4630_{0.0214}$ & $2.4748_{0.0139}$ & $2.4615_{0.0133}$ \\
\hline

\end{tabular}
\caption{
Results of evaluating the models on CopCo in the \textit{New Sentence} settings. The results are presented for the baseline and all MoRe configurations, with all training-data settings. Values are mean NLL across five folds, with standard error in the subscript.
}
\label{tab:copco_new_sentence_all_configs}
\end{table*}

\begin{table*}[t]
\centering
\small
\begin{tabular}{l|ccc|cccc}
\hline
\multicolumn{1}{c|}{Model} &
\multicolumn{3}{c|}{Training Data} &
\multicolumn{4}{c}{Test Data} \\
\cline{2-8}
\multicolumn{1}{c|}{} &
L1 & L2 & Dyslexic &
L1 & L2 & Dyslexic & all \\
\hline

Eyettention
& \checkmark & \checkmark & \checkmark
& $2.4875_{0.0818}$ & $\mathbf{2.4359_{0.1523}}$ & $2.4588_{0.0262}$ & $2.4698_{0.0476}$ \\

MoRe$_{\text{\textit{query-hard}}}$
& \checkmark & \checkmark & \checkmark
& $2.5193_{0.0904}$ & $2.4424_{0.1677}$ & $2.4965_{0.0217}$ & $2.5035_{0.0537}$ \\

MoRe$_{\text{\textit{query-soft}}}$
& \checkmark & \checkmark & \checkmark
& $2.4948_{0.0705}$ & $2.4687_{0.1588}$ & $2.4758_{0.0305}$ & $2.4848_{0.0422}$ \\

MoRe$_{\text{\textit{query-hard-shared}}}$
& \checkmark & \checkmark & \checkmark
& $2.4947_{0.0573}$ & $2.4312_{0.1506}$ & $2.4784_{0.0257}$ & $2.4826_{0.0359}$ \\

MoRe$_{\text{\textit{query-soft-shared}}}$
& \checkmark & \checkmark & \checkmark
& $2.5016_{0.0727}$ & $2.4416_{0.1719}$ & $2.4892_{0.0145}$ & $2.4884_{0.0543}$ \\

MoRe$_{\text{\textit{decoder-hard}}}$
& \checkmark & \checkmark & \checkmark
& $2.4836_{0.0662}$ & $2.5101_{0.1825}$ & $2.4919_{0.0186}$ & $2.4936_{0.0401}$ \\
\hline

\end{tabular}
\caption{
Results of evaluating the models on CopCo in \textit{New Reader} settings. The results are presented for the baseline and all MoRe configurations, with all training-data settings. Values are mean NLL across five folds, with standard error in the subscript.
}
\label{tab:copco_new_reader_all_configs}
\end{table*}

\begin{table*}[t]
\centering
\small
\renewcommand{\arraystretch}{0.95}
\setlength{\tabcolsep}{2.5pt}
\begin{tabular}{l|cccc|ccccc}
\hline
\multicolumn{1}{c|}{Model} &
\multicolumn{4}{c|}{Training Data} &
\multicolumn{5}{c}{Test Data} \\
\cline{2-10}
\multicolumn{1}{c|}{} &
L1 & L2 & L2$_{\mathrm{high}}$ & L2$_{\mathrm{low}}$ &
L1 & L2 & L2$_{\mathrm{high}}$ & L2$_{\mathrm{low}}$ & all \\
\hline

Eyettention 
& \checkmark & \checkmark & $\,\times\,$ & $\,\times\,$
& $2.218_{0.0187}$ 
& $1.865_{0.0104}$ 
& $\,\times\,$ 
& $\,\times\,$ 
& $1.939_{0.012}$ \\

MoRe$_{\text{\textit{query-hard}}}$
& \checkmark & \checkmark & $\,\times\,$ & $\,\times\,$
& $2.175_{0.016}$ & $1.868_{0.033}$ & $\,\times\,$ & $\,\times\,$
& $1.932_{0.013}$ \\

MoRe$_{\text{\textit{query-soft}}}$
& \checkmark & \checkmark & $\,\times\,$ & $\,\times\,$
& $2.198_{0.016}$ & $1.876_{0.009}$ & $\,\times\,$ & $\,\times\,$
& $1.944_{0.010}$ \\

MoRe$_{\text{\textit{query-hard-shared}}}$
& \checkmark & \checkmark & $\,\times\,$ & $\,\times\,$
& $2.163_{0.018}$ & $1.861_{0.011}$ & $\,\times\,$ & $\,\times\,$
& $1.924_{0.011}$ \\

MoRe$_{\text{\textit{query-soft-shared}}}$
& \checkmark & \checkmark & $\,\times\,$ & $\,\times\,$
& $2.169_{0.015}$ & $1.861_{0.012}$ & $\,\times\,$ & $\,\times\,$
& $1.926_{0.013}$ \\

MoRe$_{\text{\textit{decoder-hard}}}$
& \checkmark & \checkmark & $\,\times\,$ & $\,\times\,$
& $2.140_{0.014}$ & $1.865_{0.012}$ & $\,\times\,$ & $\,\times\,$
& $1.923_{0.011}$ \\
\hline

\end{tabular}
\caption{
Results of evaluating the models on CELER in the \textit{New Sentence} settings. The results are presented for the baseline and all MoRe configurations, with all training-data settings. Values are mean NLL across five folds, with standard error in the subscript.
}
\label{tab:celer_new_sentence_all_configs}
\end{table*}

\begin{table*}[t]
\centering
\small
\renewcommand{\arraystretch}{0.95}
\setlength{\tabcolsep}{2.5pt}
\begin{tabular}{l|cccc|ccccc}
\hline
\multicolumn{1}{c|}{Model} &
\multicolumn{4}{c|}{Training Data} &
\multicolumn{5}{c}{Test Data} \\
\cline{2-10}
\multicolumn{1}{c|}{} &
L1 & L2 & L2$_{\mathrm{high}}$ & L2$_{\mathrm{low}}$ &
L1 & L2 & L2$_{\mathrm{high}}$ & L2$_{\mathrm{low}}$ & all \\
\hline

Eyettention
& \checkmark & \checkmark & $\,\times\,$ & $\,\times\,$
& $2.198_{0.018}$ & $1.840_{0.007}$ & $\,\times\,$ & $\,\times\,$
& $1.915_{0.007}$ \\

MoRe$_{\text{\textit{query-hard}}}$
& \checkmark & \checkmark & $\,\times\,$ & $\,\times\,$
& $2.154_{0.015}$ & $1.844_{0.006}$ & $\,\times\,$ & $\,\times\,$
& $1.909_{0.003}$ \\

MoRe$_{\text{\textit{query-soft}}}$
& \checkmark & \checkmark & $\,\times\,$ & $\,\times\,$
& $2.149_{0.019}$ & $1.840_{0.007}$ & $\,\times\,$ & $\,\times\,$
& $1.905_{0.007}$ \\

MoRe$_{\text{\textit{query-soft-shared}}}$
  & \checkmark & \checkmark & $\times$ & $\times$
  & $2.157_{0.0219}$ & $1.836_{0.0077}$ & $\times$ & $\times$
  & $1.903_{0.0061}$ \\

MoRe$_{\text{\textit{query-hard-shared}}}$
& \checkmark & \checkmark & $\,\times\,$ & $\,\times\,$
& $2.155_{0.015}$ & $1.842_{0.007}$ & $\,\times\,$ & $\,\times\,$
& $1.907_{0.006}$ \\


MoRe$_{\text{\textit{decoder-hard}}}$
& \checkmark & \checkmark & $\,\times\,$ & $\,\times\,$
& $2.127_{0.017}$ & $1.846_{0.006}$ & $\,\times\,$ & $\,\times\,$
& $1.904_{0.004}$ \\
\hline
\end{tabular}
\caption{
Results of evaluating the models on CELER in \textit{New Reader} settings. The results are presented for the baseline and all MoRe configurations, with all training-data settings. Values are mean NLL across five folds, with standard error in the subscript.
}
\label{tab:celer_new_reader_all_configs}
\end{table*}

  \begin{table*}[t]
  \centering
  \small
  \begin{tabular}{l|ccc|cccc}
  \hline
  \multicolumn{1}{c|}{Model} &
  \multicolumn{3}{c|}{Training Data} &
  \multicolumn{4}{c}{Test Data} \\
  \cline{2-8}
  \multicolumn{1}{c|}{} &
  L1 & L2 & Dyslexic &
  L1 & L2 & Dyslexic & all \\
  \hline

  Eyettention
  & \checkmark & \checkmark & \checkmark
  & $2.5516_{0.043}$ & $2.5076_{0.0311}$ & $2.5150_{0.0200}$ & $2.5316_{0.0336}$ \\

  MoRe$_{\text{\textit{query-hard}}}$
  & \checkmark & \checkmark & \checkmark
  & $2.485_{0.030}$ & $2.478_{0.022}$ & $2.478_{0.016}$ & $2.481_{0.023}$ \\

  MoRe$_{\text{\textit{query-hard-shared}}}$
  & \checkmark & \checkmark & \checkmark
  & $\mathbf{2.463_{0.016}}$ & $\mathbf{2.454_{0.020}}$ & $\mathbf{2.461_{0.011}}$ & $\mathbf{2.461_{0.013}}$ \\

  MoRe$_{\text{\textit{query-soft}}}$
  & \checkmark & \checkmark & \checkmark
  & $2.498_{0.025}$ & $2.475_{0.021}$ & $2.475_{0.014}$ & $2.486_{0.018}$ \\

  MoRe$_{\text{\textit{query-soft-shared}}}$
  & \checkmark & \checkmark & \checkmark
  & $2.465_{0.013}$ & $2.469_{0.017}$ & $2.466_{0.006}$ & $2.466_{0.011}$ \\

  MoRe$_{\text{\textit{decoder-hard}}}$
  & \checkmark & \checkmark & \checkmark
  & $2.484_{0.021}$ & $2.493_{0.028}$ & $2.504_{0.018}$ & $2.492_{0.021}$ \\
\hline
  \end{tabular}
  \caption{
  Results of the reduced-parameter MoRe models on CopCo in the \textit{New Sentence} setting. The results are presented for the baseline and all MoRe configurations, with all training-data settings. Values are mean NLL across five
  folds, with standard error in the subscript.
  }
  \label{tab:copco_new_sentence_reduced_all_configs}
  \end{table*}

\begin{table*}[t]
\centering
\small
\renewcommand{\arraystretch}{0.95}
\setlength{\tabcolsep}{2.5pt}
\begin{tabular}{l|cccc|ccccc}
\hline
\multicolumn{1}{c|}{Model} &
\multicolumn{4}{c|}{Training Data} &
\multicolumn{5}{c}{Test Data} \\
\cline{2-10}
\multicolumn{1}{c|}{} &
L1 & L2 & L2$_{\mathrm{high}}$ & L2$_{\mathrm{low}}$ &
L1 & L2 & L2$_{\mathrm{high}}$ & L2$_{\mathrm{low}}$ & all \\
\hline
Eyettention 
& \checkmark & \checkmark & $\,\times\,$ & $\,\times\,$
& $2.218_{0.0187}$ 
& $1.865_{0.0104}$ 
& $\,\times\,$ 
& $\,\times\,$ 
& $1.939_{0.012}$ \\

  MoRe$_{\text{\textit{query-hard}}}$
  & \checkmark & \checkmark & $\times$ & $\times$
  & $2.179_{0.016}$ & $1.866_{0.011}$ & $\times$ & $\times$
  & $1.932_{0.012}$ \\

  MoRe$_{\text{\textit{query-hard-shared}}}$
  & \checkmark & \checkmark & $\times$ & $\times$
  & $2.168_{0.015}$ & $\mathbf{1.863_{0.012}}$ & $\times$ & $\times$
  & $1.927_{0.013}$ \\

  MoRe$_{\text{\textit{query-soft}}}$
  & \checkmark & \checkmark & $\times$ & $\times$
  & $2.183_{0.022}$ & $\mathbf{1.863_{0.014}}$ & $\times$ & $\times$
  & $1.931_{0.016}$ \\

  MoRe$_{\text{\textit{query-soft-shared}}}$
  & \checkmark & \checkmark & $\times$ & $\times$
  & $2.177_{0.015}$ & $\mathbf{1.863_{0.012}}$ & $\times$ & $\times$
  & $1.929_{0.012}$ \\

  MoRe$_{\text{\textit{decoder-hard}}}$
  & \checkmark & \checkmark & $\times$ & $\times$
  & $2.148_{0.012}$ & $1.871_{0.012}$ & $\times$ & $\times$
  & $1.929_{0.012}$ \\
\hline
  \end{tabular}
  \caption{
  Results of the reduced-parameter MoRe models on CELER in the \textit{New Sentence} setting. The results are presented for the baseline and all MoRe configurations, with all training-data settings. Values are mean NLL across five
  folds, with standard error in the subscript.
  }
  \label{tab:celer_new_sentence_reduced_all_configs}
  \end{table*}

\begin{table*}[t]
\centering
\small
\renewcommand{\arraystretch}{0.95}
\setlength{\tabcolsep}{2.5pt}
\begin{tabular}{l|cccc|ccccc}
\hline
\multicolumn{1}{c|}{Model} &
\multicolumn{4}{c|}{Training Data} &
\multicolumn{5}{c}{Test Data} \\
\cline{2-10}
\multicolumn{1}{c|}{} &
L1 & L2 & L2$_{\mathrm{high}}$ & L2$_{\mathrm{low}}$ &
L1 & L2 & L2$_{\mathrm{high}}$ & L2$_{\mathrm{low}}$ & all \\
\hline
Eyettention 
& \checkmark & \checkmark & $\,\times\,$ & $\,\times\,$
& $2.1981_{0.0182}$ 
& $1.8404_{0.0073}$ 
& $\,\times\,$ 
& $\,\times\,$ 
& $1.9153_{0.0067}$ \\

MoRe$_{\text{\textit{query-hard}}}$
& \checkmark & \checkmark & $\times$ & $\times$
& $2.157_{0.0205}$ & $1.843_{0.0083}$ & $\times$ & $\times$ & $1.909_{0.0070}$ \\

MoRe$_{\text{\textit{query-hard-shared}}}$
& \checkmark & \checkmark & $\times$ & $\times$
& $2.149_{0.0163}$ & $1.840_{0.0078}$ & $\times$ & $\times$ & $1.905_{0.0061}$ \\

MoRe$_{\text{\textit{query-soft}}}$
& \checkmark & \checkmark & $\times$ & $\times$
& $2.147_{0.0204}$ & $1.838_{0.0076}$ & $\times$ & $\times$ & $1.903_{0.0073}$ \\

MoRe$_{\text{\textit{query-soft-shared}}}$
& \checkmark & \checkmark & $\times$ & $\times$
& $2.157_{0.0219}$ & $\mathbf{1.836_{0.0077}}$ & $\times$ & $\times$ &
$1.903_{0.0061}$ \\

MoRe$_{\text{\textit{decoder-hard}}}$
& \checkmark & \checkmark & $\times$ & $\times$
& $2.127_{0.0195}$ & $1.844_{0.0081}$ & $\times$ & $\times$ & $1.903_{0.0059}$ \\
\hline
\end{tabular}
\caption{
Results of the reduced-parameter MoRe models on CELER in the \textit{New Reader} setting. The results are presented for the baseline and all MoRe configurations, with all training-data settings. Values are mean NLL across five folds, with standard error in the subscript.
}
\label{tab:celer_new_reader_reduced_all_configs}
\end{table*}

\begin{table*}[t]
\centering
\small
\begin{tabular}{l|ccc|cccc}
\hline
\multicolumn{1}{c|}{Model} &
\multicolumn{3}{c|}{Training Data} &
\multicolumn{4}{c}{Test Data} \\
\cline{2-8}
\multicolumn{1}{c|}{} &
L1 & Dyslexic & L2 &
L1 & Dyslexic & L2 & all \\
\hline

Eyettention 
& \checkmark & \checkmark & \checkmark 
& $2.4875_{0.0818}$ &$2.4588_{0.0262}$ & $2.4359_{0.1523}$ & $2.4698_{0.0476}$ \\

MoRe$_{\text{\textit{query-hard}}}$
& \checkmark & \checkmark & \checkmark
& $2.5139_{0.0705}$ & $2.4831_{0.0177}$ & $2.4492_{0.1664}$ & $2.4943_{0.0526}$ \\

MoRe$_{\text{\textit{query-hard-shared}}}$
& \checkmark & \checkmark & \checkmark
& $\mathbf{2.4769_{0.0821}}$
& $\mathbf{{2.4507_{0.0205}}}$
& $\mathbf{2.4161_{0.1546}}$
& $\mathbf{2.4601_{0.0444}}$ \\

MoRe$_{\text{\textit{query-soft}}}$
& \checkmark & \checkmark & \checkmark
& $2.5361_{0.0649}$ & $2.5046_{0.0274}$ & $2.4627_{0.1491}$ & $2.5166_{0.0220}$ \\

MoRe$_{\text{\textit{query-soft-shared}}}$
& \checkmark & \checkmark & \checkmark
& $2.5409_{0.0639}$ & $2.4963_{0.0212}$ & $2.4370_{0.1628}$ & $2.5139_{0.0349}$ \\

MoRe$_{\text{\textit{decoder-hard}}}$
& \checkmark & \checkmark & \checkmark
& $2.4893_{0.0651}$ & $2.4988_{0.0153}$ & $2.5240_{0.1849}$ & $2.5025_{0.0429}$ \\
\hline
\end{tabular}
\caption{
Results of the reduced-parameter MoRe models on CopCo in the \textit{New Reader} setting. The results are presented for the baseline and all MoRe configurations, with all training-data settings. Values are mean NLL across five folds, with standard error in the subscript.
}
\label{tab:copco_new_reader_reduced_all_configs}
\end{table*}

\begin{table*}[t]
\centering
\small
\setlength{\tabcolsep}{5pt}
\renewcommand{\arraystretch}{1.2}
\begin{tabular}{l|ccc|ccc}
\hline
\textbf{Dataset} &
\multicolumn{3}{c|}{NLD $\downarrow$} &
\multicolumn{3}{c}{NLL $\downarrow$} \\
\cline{2-7}
&
MoRe & Eyettention$_{\mathrm{emb}}$ & Eyettention &
MoRe & Eyettention$_{\mathrm{emb}}$ & Eyettention \\
\hline

\multicolumn{7}{c}{\textbf{New Sentence}} \\
\hline
\multicolumn{7}{l}{\textit{Training data: L1, Dyslexic and L2}} \\
\hline
CopCo & $\mathbf{0.6217_{0.002}}$ & $0.6232_{0.004}$ & $0.6369_{0.006}$ & $\mathbf{2.4366_{0.0084}}$ & $2.4538_{0.0088}$ & $2.5316_{0.0336}$ \\

\hline
\multicolumn{7}{l}{\textit{Training data: L1 and Dyslexic}} \\
\hline
CopCo & $\mathbf{0.6175_{0.005}}$ & $0.6237_{0.001}$ & $0.6224_{0.004}$ & $\mathbf{2.4623_{0.0146}}$ & $2.4914_{0.0112}$ & $2.4875_{0.0179}$ \\

\hline
\multicolumn{7}{l}{\textit{Training data: L1 and L2}} \\
\hline
\end{tabular}
\caption{Results of the ablation experiment. We report predictive performance of MoRe and Eyettention model variants
across datasets, training-data configurations, and evaluation
settings. Performance is reported using normalized Levenshtein
distance (NLD) and negative log-likelihood (NLL).
Bold indicates the best NLL and NLD performance for each configuration.}
\label{tab:abl}
\end{table*}

\subsection{Modelling within and between Group Differences in Scanpaths}
Tables~\ref{tab:CopCo_scasim_group_comparison_combined}--\ref{tab:celer_scasim_group_comparison_reduced} report the within- and between-group ScaSim results for human scanpaths, Eyettention, and the best-performing MoRe configurations on CopCo and CELER. The tables include results for both the full-parameter and reduced-parameter MoRe models under the \textit{New Sentence} and \textit{New Reader} evaluation settings.

\subsection{Models’ Capacity to Emulate Psycholinguistic Phenomena}
\label{sec:results_lmms}
\begin{figure*}[ht]
    \centering
    \includegraphics[width=\linewidth]{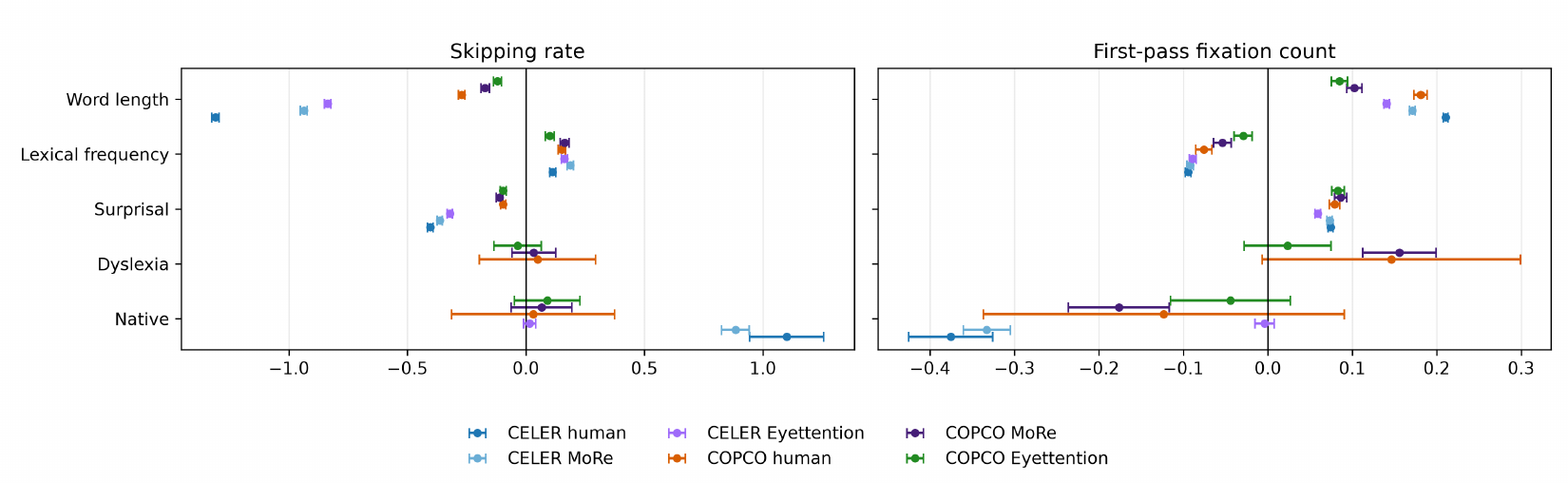}
    \caption{Fixed-effect estimates for human and
  synthetic reading behaviour on CELER and CopCo, predicted in the \textit{New Reader} settings. Points show estimated coefficients from generalized linear
  mixed models predicting skipping rate and first-pass fixation count.
  Error bars indicate 95\% confidence intervals.
  Predictors include z-normalized word length, lexical frequency,
  surprisal, whether the reader is affected by dyslexia, and whether the reader is a native speaker of the stimulus' language,
  with reader-specific and sentence-specific random intercepts.}
    \label{fig:read_meas_add}
\end{figure*}

\begin{figure*}[ht]
    \centering
    \includegraphics[width=\linewidth]{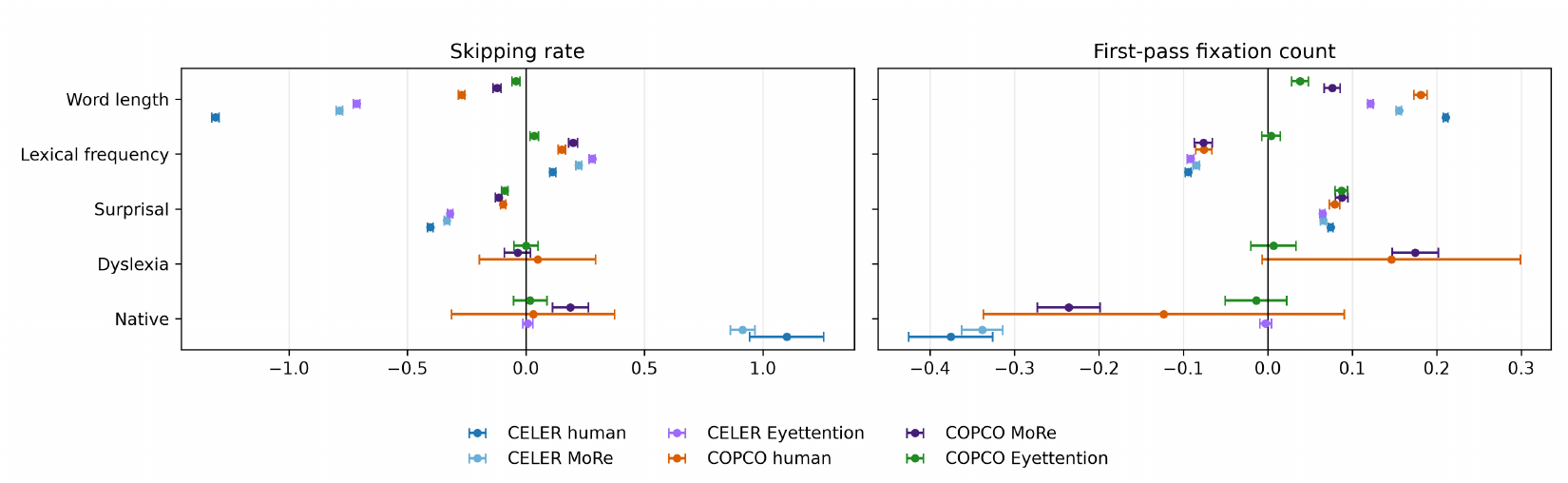}
    \caption{Fixed-effect estimates for human and
  synthetic reading behaviour on CELER and CopCo, predicted in the \textit{New Sentence} settings. Points show estimated coefficients from generalized linear
  mixed models predicting skipping rate and first-pass fixation count.
  Error bars indicate 95\% confidence intervals.
  Predictors include z-normalized word length, lexical frequency,
  surprisal, whether the reader is affected by dyslexia, and whether the reader is a native speaker of the stimulus' language,
  with reader-specific and sentence-specific random intercepts.}
    \label{fig:read_meas_add_2}
\end{figure*}

\begin{figure*}[ht]
    \centering
    \includegraphics[width=\linewidth]{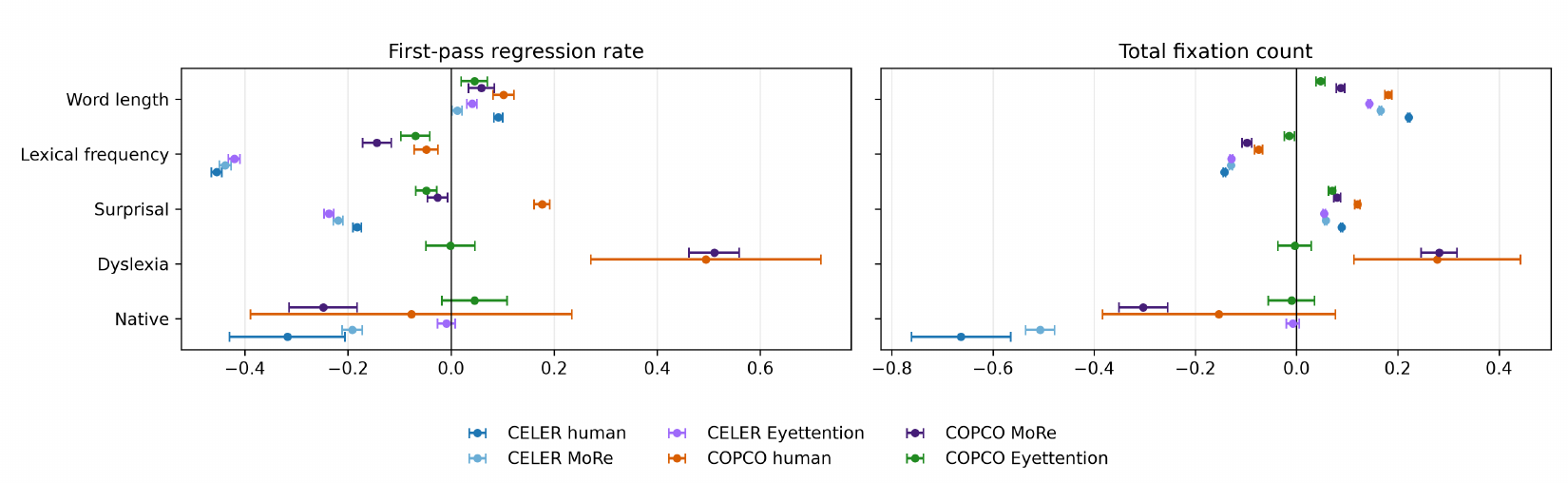}
    \caption{Fixed-effect estimates for human and
  synthetic reading behaviour on CELER and CopCo, predicted in the \textit{New Sentence} settings. Points show estimated coefficients from generalized linear
  mixed models predicting first-pass regression rate and total fixation count.
  Error bars indicate 95\% confidence intervals.
  Predictors include z-normalized word length, lexical frequency,
  surprisal, whether the reader is affected by dyslexia, and whether the reader is a native speaker of the stimulus' language,
  with reader-specific and sentence-specific random intercepts.}
    \label{fig:read_meas_add_3}
\end{figure*}

In this section, we provide additional results on the models' capacity to emulate psycholinguistic phenomena observed in human reading behaviour. Specifically, as shown in Fig.~\ref{fig:read_meas_add}-~\ref{fig:read_meas_add_3}, MoRe generally reproduces both the direction and the relative magnitude of the effects observed in the human data for skipping rate and first-pass fixation count. For the lexical predictors, MoRe captures the expected effects of word length, lexical frequency, and surprisal across both datasets, although the correspondence in effect magnitude varies across reading measures. Importantly, MoRe also more closely reproduces the effects associated with reader characteristics.

\begin{table*}[t]
\centering
\small
\setlength{\tabcolsep}{3pt}
\begin{tabular}{l|ccc|ccc}
\hline
Data &
\multicolumn{3}{c|}{Within Group} &
\multicolumn{3}{c}{Between Group} \\
\cline{2-7}
&
L1 & Dyslexic & L2 &
L1--Dyslexic & L1--L2 & L2--Dyslexic \\
\hline

\multicolumn{7}{c}{\textbf{New Sentence}} \\
\hline

\multicolumn{7}{l}{\textit{Training data: L1, Dyslexic and L2}} \\
\midrule
Human
& $9.06_{0.21}$ & $14.25_{0.40}$ & $15.29_{0.63}$
& $11.96_{0.29}$ & $11.96_{0.29}$ & $14.10_{0.40}$ \\

Eyettention
& $11.19_{0.25}$ & $11.09_{0.33}$ & $12.90_{0.65}$
& $11.30_{0.27}$ & $\mathbf{11.92_{0.31}}$ & $11.91_{0.35}$ \\

MoRe$_{\text{\textit{decoder-soft-shared}}}$
& $9.28_{0.21}$ & $\mathbf{13.39_{0.40}}$ & $13.77_{0.67}$
& $\mathbf{11.80_{0.29}}$ & $11.71_{0.30}$ & $13.74_{0.39}$ \\

MoRe$_{\text{\textit{full-hard-shared}}}$
& $\mathbf{8.93_{0.21}}$ & $12.93_{0.39}$ & $\mathbf{14.61_{0.77}}$
& $11.58_{0.28}$ & $11.91_{0.31}$ & $\mathbf{14.14_{0.39}}$ \\

\midrule
\multicolumn{7}{l}{\textit{Training data: L1 and Dyslexic}} \\
\midrule
Human
& $8.73_{0.20}$ & $14.25_{0.40}$ & $\,\times\,$
& $11.97_{0.29}$ & $\,\times\,$ & $\,\times\,$ \\

Eyettention
& $10.77_{0.27}$ & $10.63_{0.31}$ & $\,\times\,$
& $10.83_{0.27}$ & $\,\times\,$ & $\,\times\,$ \\

MoRe$_{\text{\textit{decoder-soft-shared}}}$
& $\mathbf{8.78_{0.19}}$ & $13.65_{0.39}$ & $\,\times\,$
& $11.66_{0.27}$ & $\,\times\,$ & $\,\times\,$ \\

MoRe$_{\text{\textit{full-hard-shared}}}$
& $9.11_{0.22}$ & $\mathbf{14.11_{0.41}}$ & $\,\times\,$
& $\mathbf{12.14_{0.30}}$ & $\,\times\,$ & $\,\times\,$ \\

\midrule
\multicolumn{7}{l}{\textit{Training data: L1 and L2}} \\
\midrule
Human
& $9.06_{0.21}$ & $\,\times\,$ & $15.29_{0.63}$
& $\,\times\,$ & $11.96_{0.29}$ & $\,\times\,$ \\

Eyettention
& $10.60_{0.24}$ & $\,\times\,$ & $12.11_{0.58}$
& $\,\times\,$ & $10.92_{0.27}$ & $\,\times\,$ \\

MoRe$_{\text{\textit{decoder-soft-shared}}}$
& $9.60_{0.22}$ & $\,\times\,$ & $13.58_{0.60}$
& $\,\times\,$ & $\mathbf{12.28_{0.32}}$ & $\,\times\,$ \\

MoRe$_{\text{\textit{full-soft-shared}}}$
& $\mathbf{8.99_{0.20}}$ & $\,\times\,$ & $\mathbf{13.69_{0.67}}$
& $\,\times\,$ & $11.60_{0.29}$ & $\,\times\,$ \\

\hline
\multicolumn{7}{c}{\textbf{New Reader}} \\
\hline

\multicolumn{7}{l}{\textit{Training data: L1, Dyslexic and L2}} \\
\midrule
Human
& $9.06_{0.21}$ & $14.25_{0.40}$ & $15.29_{0.63}$
& $11.96_{0.29}$ & $11.96_{0.29}$ & $14.10_{0.40}$ \\

Eyettention
& $10.78_{0.24}$ & $10.96_{0.31}$ & $12.30_{0.62}$
& $10.89_{0.25}$ & $11.50_{0.30}$ & $11.72_{0.33}$ \\

MoRe$_{\text{\textit{decoder-soft-shared}}}$
& $9.56_{0.22}$ & $\mathbf{13.53_{0.42}}$ & $\mathbf{14.47_{0.71}}$
& $\mathbf{12.20_{0.31}}$ & $\mathbf{11.93_{0.30}}$ & $\mathbf{14.09_{0.41}}$ \\

MoRe$_{\text{\textit{full-soft-shared}}}$
& $\mathbf{9.54_{0.21}}$ & $13.02_{0.37}$ & $13.90_{0.63}$
& $11.66_{0.27}$ & $11.64_{0.28}$ & $13.26_{0.35}$ \\

\midrule
\multicolumn{7}{l}{\textit{Training data: L1 and Dyslexic}} \\
\midrule
Human
& $8.73_{0.20}$ & $14.25_{0.40}$ & $\,\times\,$
& $11.97_{0.29}$ & $\,\times\,$ & $\,\times\,$ \\

Eyettention
& $10.53_{0.25}$ & $10.30_{0.30}$ & $\,\times\,$
& $10.54_{0.24}$ & $\,\times\,$ & $\,\times\,$ \\

MoRe$_{\text{\textit{full-hard-shared}}}$
& $8.68_{0.20}$ & $\mathbf{13.48_{0.37}}$ & $\,\times\,$
& $\mathbf{11.82_{0.28}}$ & $\,\times\,$ & $\,\times\,$ \\

MoRe$_{\text{\textit{full-soft-shared}}}$
& $\mathbf{8.69_{0.20}}$ & $13.41_{0.40}$ & $\,\times\,$
& $11.66_{0.28}$ & $\,\times\,$ & $\,\times\,$ \\

\midrule
\multicolumn{7}{l}{\textit{Training data: L1 and L2}} \\
\midrule
Human
& $9.06_{0.21}$ & $\,\times\,$ & $15.29_{0.63}$
& $\,\times\,$ & $11.96_{0.29}$ & $\,\times\,$ \\

Eyettention
& $9.77_{0.20}$ & $\,\times\,$ & $10.76_{0.50}$
& $\,\times\,$ & $10.28_{0.24}$ & $\,\times\,$ \\

MoRe$_{\text{\textit{decoder-soft-shared}}}$
& $9.36_{0.20}$ & $\,\times\,$ & $\mathbf{13.63_{0.70}}$
& $\,\times\,$ & $\mathbf{11.83_{0.30}}$ & $\,\times\,$ \\

MoRe$_{\text{\textit{full-soft-shared}}}$
& $\mathbf{9.24_{0.21}}$ & $\,\times\,$ & $13.12_{0.67}$
& $\,\times\,$ & $11.66_{0.30}$ & $\,\times\,$ \\

\end{tabular}
\caption{
Within- and between-group distances on human and generated scanpaths from CopCo measured with ScaSim. Results are reported for the baseline and MoRe models with full parameters trained and evaluated on three reader-group configurations: L1 readers with and without dyslexia and L2 readers; L1 readers with and without dyslexia; and L1 non-dyslexic and L2 readers. Values are macro-averaged over test sentences, with standard error across sentences shown in the subscript. Values closer to Human indicate better results.
}
\label{tab:CopCo_scasim_group_comparison_combined}
\end{table*}

\begin{table*}[t]
\centering
\small
\renewcommand{\arraystretch}{0.95}
\setlength{\tabcolsep}{2.5pt}
\begin{tabular}{l|cccc|cccc}
\hline
Data &
\multicolumn{4}{c|}{Within Group} &
\multicolumn{4}{c}{Between Group} \\
\cline{2-9}
&
L1 & L2 & L2$_{\mathrm{high}}$ & L2$_{\mathrm{low}}$ &
L1--L2 & L1--L2$_{\mathrm{high}}$ & L1--L2$_{\mathrm{low}}$ & L2$_{\mathrm{high}}$--L2$_{\mathrm{low}}$ \\
\midrule

\multicolumn{9}{c}{\textbf{New Sentence}} \\
\midrule

\multicolumn{9}{l}{\textit{Training data: L1 and L2}} \\
\midrule

Human
& $8.48_{0.39}$
& $14.32_{0.40}$
& $\,\times\,$
& $\,\times\,$
& $14.34_{0.41}$
& $\,\times\,$
& $\,\times\,$
& $\,\times\,$ \\

Eyettention
& $14.05_{0.40}$
& $\mathbf{14.09_{0.38}}$
& $\,\times\,$
& $\,\times\,$
& $14.07_{0.38}$
& $\,\times\,$
& $\,\times\,$
& $\,\times\,$ \\

MoRe$_{\text{\textit{full-hard-shared}}}$
& $\mathbf{9.57_{0.39}}$
& $15.13_{0.41}$
& $\,\times\,$
& $\,\times\,$
& $14.72_{0.42}$
& $\,\times\,$
& $\,\times\,$
& $\,\times\,$ \\

MoRe$_{\text{\textit{full-soft-shared}}}$
& $9.58_{0.38}$
& $15.17_{0.40}$
& $\,\times\,$
& $\,\times\,$
& $\mathbf{14.55_{0.41}}$
& $\,\times\,$
& $\,\times\,$
& $\,\times\,$ \\

\midrule
\multicolumn{9}{l}{\textit{Training data: L1, L2$_{\mathrm{high}}$ and L2$_{\mathrm{low}}$}} \\
\midrule

Human
& $8.480_{0.39}$
& $\,\times\,$
& $13.39_{0.45}$
& $14.97_{0.37}$
& $\,\times\,$
& $13.06_{0.45}$
& $16.93_{0.40}$
& $15.07_{0.39}$ \\

Eyettention
& $14.053_{0.40}$
& $\,\times\,$
& $14.09_{0.38}$
& $\mathbf{14.08_{0.39}}$
& $\,\times\,$
& $14.07_{0.38}$
& $14.06_{0.39}$
& $14.08_{0.38}$ \\

MoRe$_{\text{\textit{decoder-hard-shared}}}$
& $\mathbf{9.18_{0.35}}$
& $\,\times\,$
& $14.10_{0.46}$
& $15.99_{0.38}$
& $\,\times\,$
& $13.38_{0.45}$
& $\mathbf{17.03_{0.42}}$
& $15.84_{0.40}$ \\

MoRe$_{\text{\textit{full-soft-shared}}}$
& $9.32_{0.38}$
& $\,\times\,$
& $\mathbf{13.94_{0.48}}$
& $16.05_{0.41}$
& $\,\times\,$
& $\mathbf{13.32_{0.47}}$
& $17.13_{0.48}$
& $\mathbf{15.82_{0.44}}$ \\

\midrule
\multicolumn{9}{c}{\textbf{New Reader}} \\
\midrule

\multicolumn{9}{l}{\textit{Training data: L1 and L2}} \\
\midrule

Human
& $8.48_{0.39}$
& $14.32_{0.40}$
& $\,\times\,$
& $\,\times\,$
& $14.34_{0.41}$
& $\,\times\,$
& $\,\times\,$
& $\,\times\,$ \\

Eyettention
& $15.43_{0.44}$
& $15.41_{0.41}$
& $\,\times\,$
& $\,\times\,$
& $15.42_{0.42}$
& $\,\times\,$
& $\,\times\,$
& $\,\times\,$ \\

MoRe$_{\text{\textit{decoder-hard-shared}}}$
& $\mathbf{9.70_{0.39}}$
& $\mathbf{15.04_{0.41}}$
& $\,\times\,$
& $\,\times\,$
& $\mathbf{14.46_{0.41}}$
& $\,\times\,$
& $\,\times\,$
& $\,\times\,$ \\

MoRe$_{\text{\textit{decoder-soft-shared}}}$
& $9.91_{0.38}$
& $15.54_{0.40}$
& $\,\times\,$
& $\,\times\,$
& $15.067_{0.41}$
& $\,\times\,$
& $\,\times\,$
& $\,\times\,$ \\

\midrule
\multicolumn{9}{l}{\textit{Training data: L1, L2$_{\mathrm{high}}$ and L2$_{\mathrm{low}}$}} \\
\midrule

Human
& $8.48_{0.39}$
& $\,\times\,$
& $13.39_{0.45}$
& $14.97_{0.37}$
& $\,\times\,$
& $13.06_{0.45}$
& $16.93_{0.40}$
& $15.07_{0.39}$ \\

Eyettention
& $15.18_{0.43}$
& $\,\times\,$
& $15.16_{0.42}$
& $\mathbf{15.29_{0.41}}$
& $\,\times\,$
& $15.18_{0.41}$
& $15.2346_{0.41}$
& $\mathbf{15.21_{0.41}}$ \\

MoRe$_{\text{\textit{full-hard-shared}}}$
& $9.49_{0.39}$
& $\,\times\,$
& $14.18_{0.44}$
& $16.22_{0.35}$
& $\,\times\,$
& $13.57_{0.45}$
& $\mathbf{17.14_{0.38}}$
& $15.92_{0.37}$ \\

MoRe$_{\text{\textit{full-soft-shared}}}$
& $\mathbf{9.07_{0.36}}$
& $\,\times\,$
& $\mathbf{13.77_{0.43}}$
& $16.00_{0.36}$
& $\,\times\,$
& $\mathbf{13.02_{0.42}}$
& $17.18_{0.39}$
& $15.84_{0.38}$ \\

\end{tabular}
\caption{
Within- and between-group distances on human and generated scanpaths from CELER measured with ScaSim. Results are reported for the baseline and MoRe models with full parameters trained and evaluated on two reader-group configurations: L1 and L2 readers, and L1 readers with high- and low-proficiency L2 readers. Values are macro-averaged over test sentences, with standard error across sentences shown in the subscript. Values closer to Human indicate better results.
}
\label{tab:celer_scasim_combined}
\end{table*}

\begin{table*}[t]
\centering
\small
\setlength{\tabcolsep}{3pt}
\begin{tabular}{l|ccc|ccc}
\hline
Data &
\multicolumn{3}{c|}{Within Group} &
\multicolumn{3}{c}{Between Group} \\
\cline{2-7}
&
L1 & Dyslexic & L2 &
L1--Dyslexic & L1--L2 & L2--Dyslexic \\
\hline

\multicolumn{7}{c}{\textbf{New Sentence}} \\
\hline

\multicolumn{7}{l}{\textit{Training data: L1, Dyslexic and L2}} \\
\midrule
Human
& $9.06_{0.21}$ & $14.25_{0.40}$ & $15.29_{0.63}$
& $11.96_{0.29}$ & $11.96_{0.29}$ & $14.10_{0.40}$ \\

Eyettention
& $11.19_{0.25}$ & $11.09_{0.33}$ & $\mathbf{12.90_{0.65}}$
& $11.30_{0.27}$ & $\mathbf{11.92_{0.31}}$ & $11.91_{0.35}$ \\

MoRe$_{\text{\textit{query-hard-shared}}}$
& $\mathbf{10.47_{0.25}}$ & $\mathbf{11.97_{0.35}}$ & $12.63_{0.59}$
& $\mathbf{11.50_{0.27}}$ & $11.86_{0.31}$ & $\mathbf{12.90_{0.36}}$ \\

\midrule
\multicolumn{7}{l}{\textit{Training data: L1 and Dyslexic}} \\
\midrule
Human
& $8.73_{0.20}$ & $14.25_{0.40}$ & $\,\times\,$
& $11.97_{0.29}$ & $\,\times\,$ & $\,\times\,$ \\

Eyettention
& $10.77_{0.27}$ & $10.63_{0.31}$ & $\,\times\,$
& $\mathbf{10.83_{0.27}}$ & $\,\times\,$ & $\,\times\,$ \\

MoRe$_{\text{\textit{query-soft-shared}}}$
& $\mathbf{10.41_{0.24}}$ & $\mathbf{11.19_{0.32}}$ & $\,\times\,$
& $10.78_{0.25}$ & $\,\times\,$ & $\,\times\,$ \\

\midrule
\multicolumn{7}{l}{\textit{Training data: L1 and L2}} \\
\midrule
Human
& $9.06_{0.21}$ & $\,\times\,$ & $15.29_{0.63}$
& $\,\times\,$ & $11.96_{0.29}$ & $\,\times\,$ \\

Eyettention
& $10.60_{0.24}$ & $\,\times\,$ & $12.11_{0.58}$
& $\,\times\,$ & $10.92_{0.27}$ & $\,\times\,$ \\

MoRe$_{\text{\textit{full-hard}}}$
& $\mathbf{9.30_{0.21}}$ & $\,\times\,$ & $\mathbf{14.46_{0.68}}$
& $\,\times\,$ & $\mathbf{12.14_{0.31}}$ & $\,\times\,$ \\

\hline
\multicolumn{7}{c}{\textbf{New Reader}} \\
\hline

\multicolumn{7}{l}{\textit{Training data: L1, Dyslexic and L2}} \\
\midrule
Human
& $9.06_{0.21}$ & $14.25_{0.40}$ & $15.29_{0.63}$
& $11.96_{0.29}$ & $11.96_{0.29}$ & $14.10_{0.40}$ \\

Eyettention
& $10.78_{0.24}$ & $10.96_{0.31}$ & $12.30_{0.62}$
& $\mathbf{10.89_{0.25}}$ & $\mathbf{11.50_{0.30}}$ & $11.72_{0.33}$ \\

MoRe$_{\text{\textit{query-hard-shared}}}$
& $\mathbf{10.00_{0.23}}$ & $\mathbf{11.00_{0.30}}$ & $\mathbf{13.08_{0.61}}$
& $10.70_{0.25}$ & $11.41_{0.28}$ & $\mathbf{11.89_{0.32}}$ \\

\midrule
\multicolumn{7}{l}{\textit{Training data: L1 and Dyslexic}} \\
\midrule
Human
& $8.73_{0.20}$ & $14.25_{0.40}$ & $\,\times\,$
& $11.97_{0.29}$ & $\,\times\,$ & $\,\times\,$ \\

Eyettention
& $10.53_{0.25}$ & $10.30_{0.30}$ & $\,\times\,$
& $10.54_{0.24}$ & $\,\times\,$ & $\,\times\,$ \\

MoRe$_{\text{\textit{decoder-hard-shared}}}$
& $\mathbf{9.08_{0.22}}$ & $\mathbf{14.48_{0.44}}$ & $\,\times\,$
& $\mathbf{12.44_{0.32}}$ & $\,\times\,$ & $\,\times\,$ \\

\midrule
\multicolumn{7}{l}{\textit{Training data: L1 and L2}} \\
\midrule
Human
& $9.06_{0.21}$ & $\,\times\,$ & $15.29_{0.63}$
& $\,\times\,$ & $11.96_{0.29}$ & $\,\times\,$ \\

Eyettention
& $\mathbf{9.77_{0.20}}$ & $\,\times\,$ & $10.76_{0.50}$
& $\,\times\,$ & $10.28_{0.24}$ & $\,\times\,$ \\

MoRe$_{\text{\textit{query-soft-shared}}}$
& $10.66_{0.24}$ & $\,\times\,$ & $\mathbf{12.65_{0.56}}$
& $\,\times\,$ & $\mathbf{11.48_{0.27}}$ & $\,\times\,$ \\

\hline
\end{tabular}
\caption{
Within- and between-group distances on human and generated scanpaths from CopCo measured with ScaSim. Results
are reported for the baseline and reduced-parameter MoRe models trained and evaluated on three reader-group
configurations: L1 readers with and without dyslexia and L2 readers; L1 readers with and without dyslexia;
and L1 non-dyslexic and L2 readers. Values are macro-averaged over test sentences, with standard error across
sentences shown in the subscript. Values closer to Human indicate better results.
}
\label{tab:CopCo_scasim_group_comparison_reduced}
\end{table*}

    \begin{table*}[t]
  \centering
  \small
  \setlength{\tabcolsep}{2.5pt}
  \begin{tabular}{l|cccc|cccc}
  \hline
  Data &
  \multicolumn{4}{c|}{Within Group} &
  \multicolumn{4}{c}{Between Group} \\
  \cline{2-9}
  &
  L1 & L2 & L2$_{\mathrm{high}}$ & L2$_{\mathrm{low}}$ &
  L1--L2 & L1--L2$_{\mathrm{high}}$ & L1--L2$_{\mathrm{low}}$ &
  L2$_{\mathrm{high}}$--L2$_{\mathrm{low}}$ \\
  \hline

  \multicolumn{9}{c}{\textbf{New Sentence}} \\
  \hline

  \multicolumn{9}{l}{\textit{Training data: L1 and L2}} \\
  \midrule
  Human
  & $8.48_{0.39}$ & $14.32_{0.40}$ & $\,\times\,$ & $\,\times\,$
  & $14.34_{0.41}$ & $\,\times\,$ & $\,\times\,$ & $\,\times\,$ \\

  Eyettention
  & $14.05_{0.40}$ & $\mathbf{14.09_{0.38}}$ & $\,\times\,$ & $\,\times\,$
  & $\mathbf{14.07_{0.38}}$ & $\,\times\,$ & $\,\times\,$ & $\,\times\,$ \\

  MoRe$_{\text{\textit{full-hard}}}$
  & $\mathbf{9.62_{0.37}}$ & $15.36_{0.44}$ & $\,\times\,$ & $\,\times\,$
  & $14.82_{0.45}$ & $\,\times\,$ & $\,\times\,$ & $\,\times\,$ \\

  \midrule
  \multicolumn{9}{l}{\textit{Training data: L1, L2 high and L2 low}} \\
  \midrule
  Human
  & $8.48_{0.39}$ & $\,\times\,$ & $13.39_{0.44}$ & $14.97_{0.37}$
  & $\,\times\,$ & $13.05_{0.44}$ & $16.93_{0.40}$ & $15.07_{0.39}$ \\

  Eyettention
  & $14.05_{0.40}$ & $\,\times\,$ & $14.09_{0.38}$ & $\mathbf{14.08_{0.39}}$
  & $\,\times\,$ & $14.07_{0.38}$ & $14.06_{0.39}$ & $14.08_{0.38}$ \\

  MoRe$_{\text{\textit{full-hard}}}$
  & $\mathbf{9.11_{0.38}}$ & $\,\times\,$ & $\mathbf{13.97_{0.43}}$ & $15.98_{0.35}$
  & $\,\times\,$ & $\mathbf{13.21_{0.41}}$ & $\mathbf{16.49_{0.35}}$ & $\mathbf{15.61_{0.36}}$ \\

  \hline
  \multicolumn{9}{c}{\textbf{New Reader}} \\
  \hline

  \multicolumn{9}{l}{\textit{Training data: L1 and L2}} \\
  \midrule
  Human
  & $8.48_{0.39}$ & $14.32_{0.40}$ & $\,\times\,$ & $\,\times\,$
  & $14.34_{0.41}$ & $\,\times\,$ & $\,\times\,$ & $\,\times\,$ \\

  Eyettention
  & $15.43_{0.44}$ & $15.41_{0.41}$ & $\,\times\,$ & $\,\times\,$
  & $15.42_{0.42}$ & $\,\times\,$ & $\,\times\,$ & $\,\times\,$ \\

  MoRe$_{\text{\textit{full-hard}}}$
  & $\mathbf{10.26_{0.41}}$ & $\mathbf{15.29_{0.42}}$ & $\,\times\,$ & $\,\times\,$
  & $\mathbf{14.91_{0.43}}$ & $\,\times\,$ & $\,\times\,$ & $\,\times\,$ \\

  \midrule
  \multicolumn{9}{l}{\textit{Training data: L1, L2 high and L2 low}} \\
  \midrule
  Human
  & $8.48_{0.39}$ & $\,\times\,$ & $13.39_{0.44}$ & $14.97_{0.37}$
  & $\,\times\,$ & $13.06_{0.44}$ & $16.93_{0.40}$ & $15.07_{0.39}$ \\

  Eyettention
  & $15.18_{0.42}$ & $\,\times\,$ & $15.16_{0.42}$ & $\mathbf{15.29_{0.41}}$
  & $\,\times\,$ & $15.18_{0.41}$ & $15.23_{0.41}$ & $15.21_{0.41}$ \\

  MoRe$_{\text{\textit{query-soft}}}$
  & $\mathbf{12.98_{0.42}}$ & $\,\times\,$ & $\mathbf{14.30_{0.42}}$ & $15.66_{0.42}$
  & $\,\times\,$ & $\mathbf{13.92_{0.41}}$ & $\mathbf{15.24_{0.42}}$ & $\mathbf{15.20_{0.41}}$ \\

  \hline
  \end{tabular}
  \caption{
  Within- and between-group distances on human and generated scanpaths from CELER measured with ScaSim. Results are reported for the baseline and reduced-parameter MoRe models trained and evaluated
  on two reader-group configurations: L1 and L2 readers; and L1, high-proficiency L2, and low-proficiency L2
  readers. Values are macro-averaged over test sentences, with standard error across sentences shown in the
  subscript. Values closer to Human indicate better results.
  }
  \label{tab:celer_scasim_group_comparison_reduced}
  \end{table*}

\section{Expert Choice}
Tables~\ref{tab:celer_new_reader_l1_l2_decoder_soft_shared_dominant_experts_all_folds}--\ref{tab:CopCo_new_text_non_dyslexic_full_soft_shared_dominant_experts_all_folds} report the dominant experts and their average routing weights for each reader group for the best-performing MoRe configurations. The tables cover both CopCo and CELER under the \textit{New Sentence} and \textit{New Reader} evaluation settings.

\begin{table*}[ht]
\centering
\small
\begin{tabular}{llccccc}
\hline
Group & Layer & Fold 0 & Fold 1 & Fold 2 & Fold 3 & Fold 4 \\
\hline
L2 & 1 & $1 (0.584)$ & $1 (0.691)$ & $0 (0.571)$ & $0 (0.999)$ & $0 (0.732)$ \\
L2 & 2 & $1 (0.643)$ & $0 (0.721)$ & $1 (0.826)$ & $\mathbf{0 (0.606)}$ & $1 (0.630)$ \\
L2 & 3 & $0 (0.588)$ & $\mathbf{0 (0.520)}$ & $\mathbf{0 (0.770)}$ & $\mathbf{1 (0.540)}$ & $\mathbf{1 (0.703)}$ \\
L2 & 4 & $1 (0.922)$ & $0 (0.819)$ & $1 (0.749)$ & $1 (0.704)$ & $0 (0.697)$ \\
L2 & 5 & $0 (0.544)$ & $1 (0.528)$ & $\mathbf{0 (0.647)}$ & $\mathbf{1 (0.579)}$ & $\mathbf{1 (0.531)}$ \\
\hline
L1 & 1 & $1 (0.530)$ & $1 (0.631)$ & $0 (0.719)$ & $0 (0.611)$ & $0 (0.775)$ \\
L1 & 2 & $1 (0.823)$ & $0 (1.000)$ & $1 (0.875)$ & $\mathbf{1 (0.513)}$ & $1 (0.605)$ \\
L1 & 3 & $0 (0.815)$ & $\mathbf{1 (0.864)}$ & $\mathbf{1 (0.578)}$ & $\mathbf{0 (0.656)}$ & $\mathbf{0 (0.756)}$ \\
L1 & 4 & $1 (0.836)$ & $0 (0.733)$ & $1 (0.782)$ & $1 (0.614)$ & $0 (0.829)$ \\
L1 & 5 & $0 (0.638)$ & $1 (0.698)$ & $\mathbf{1 (0.595)}$ & $\mathbf{0 (0.652)}$ & $\mathbf{0 (0.524)}$ \\
\end{tabular}
\caption{Dominant experts at inference for full parameter MoRe configuration with soft shared routing in decoder layers, trained and tested on L1 and L2 reader groups from CELER in \textit{New Reader} settings. Each cell reports the dominant expert index with its average routing weight across all generated scanpath steps in parentheses. The dominant experts that differ between the groups are in bold.}
\label{tab:celer_new_reader_l1_l2_decoder_soft_shared_dominant_experts_all_folds}
\end{table*}

\begin{table*}[ht]
\centering
\small
\begin{tabular}{llccccc}
\hline
Group & Layer & Fold 0 & Fold 1 & Fold 2 & Fold 3 & Fold 4 \\
\hline
L1 & Query & $2 (1.000)$ & $2 (0.634)$ & $\mathbf{2 (0.781)}$ & $2 (1.000)$ & $1 (0.443)$ \\
L1 & 1 & $1 (0.810)$ & $0 (0.719)$ & $0 (0.831)$ & $1 (0.927)$ & $1 (0.999)$ \\
L1 & 2 & $0 (0.896)$ & $0 (0.764)$ & $2 (0.985)$ & $0 (0.580)$ & $1 (0.981)$ \\
L1 & 3 & $\mathbf{1 (0.531)}$ & $\mathbf{0 (0.488)}$ & $2 (0.598)$ & $\mathbf{0 (0.463)}$ & $\mathbf{0 (0.476)}$ \\
L1 & 4 & $2 (0.698)$ & $0 (0.801)$ & $\mathbf{0 (0.537)}$ & $0 (0.694)$ & $1 (0.500)$ \\
L1 & 5 & $2 (0.571)$ & $2 (0.408)$ & $\mathbf{0 (0.411)}$ & $0 (0.529)$ & $\mathbf{2 (0.392)}$ \\
\hline
L2$_{high}$ & Query & $2 (0.888)$ & $2 (0.945)$ & $0 (0.583)$ & $2 (0.645)$ & $1 (0.940)$ \\
L2$_{high}$ & 1 & $1 (0.692)$ & $0 (0.497)$ & $0 (0.801)$ & $1 (0.766)$ & $1 (0.939)$ \\
L2$_{high}$ & 2 & $0 (0.796)$ & $0 (0.711)$ & $2 (0.640)$ & $0 (0.521)$ & $1 (0.665)$ \\
L2$_{high}$ & 3 & $2 (0.570)$ & $2 (0.519)$ & $2 (0.572)$ & $\mathbf{2 (0.440)}$ & $2 (0.656)$ \\
L2$_{high}$ & 4 & $2 (0.665)$ & $0 (0.638)$ & $2 (0.417)$ & $0 (0.537)$ & $1 (0.559)$ \\
L2$_{high}$ & 5 & $2 (0.558)$ & $2 (0.538)$ & $1 (0.407)$ & $0 (0.376)$ & $1 (0.554)$ \\
\hline
L2$_{low}$ & Query & $2 (0.412)$ & $2 (1.000)$ & $0 (0.707)$ & $\mathbf{0 (0.497)}$ & $1 (0.997)$ \\
L2$_{low}$ & 1 & $1 (0.508)$ & $0 (0.450)$ & $0 (0.714)$ & $1 (0.685)$ & $1 (0.749)$ \\
L2$_{low}$ & 2 & $0 (0.696)$ & $0 (0.666)$ & $2 (0.563)$ & $0 (0.599)$ & $1 (0.587)$ \\
L2$_{low}$ & 3 & $2 (0.561)$ & $2 (0.665)$ & $2 (0.502)$ & $\mathbf{1 (0.439)}$ & $2 (0.589)$ \\
L2$_{low}$ & 4 & $2 (0.663)$ & $0 (0.579)$ & $2 (0.344)$ & $0 (0.458)$ & $1 (0.624)$ \\
L2$_{low}$ & 5 & $2 (0.508)$ & $2 (0.538)$ & $1 (0.486)$ & $\mathbf{1 (0.355)}$ & $1 (0.587)$ \\
\hline
\end{tabular}
\caption{Dominant experts at inference for full parameter MoRe configuration with soft shared routing in query and decoder layers, trained and tested on L1, L2 high and low proficiency reader groups from CELER in \textit{New Reader} settings. Each cell reports the dominant expert index with its average routing weight across all generated scanpath steps in parentheses. The dominant experts that differ between the groups are in bold.}
\label{tab:celer_new_reader_l1_l2h_l2l_full_soft_shared_dominant_experts_all_folds}
\end{table*}

\begin{table*}[ht]
\centering
\small
\begin{tabular}{llccccc}
\hline
Group & Layer & Fold 0 & Fold 1 & Fold 2 & Fold 3 & Fold 4 \\
\hline
L2 & Query & $\mathbf{1 (0.990)}$ & $1 (0.643)$ & $\mathbf{0 (0.995)}$ & $0 (0.730)$ & $0 (0.531)$ \\
L2 & 1 & $1 (0.842)$ & $1 (0.881)$ & $1 (0.838)$ & $1 (0.625)$ & $0 (0.597)$ \\
L2 & 2 & $0 (0.633)$ & $1 (0.568)$ & $1 (0.771)$ & $\mathbf{0 (0.582)}$ & $0 (0.729)$ \\
L2 & 3 & $1 (0.947)$ & $\mathbf{0 (0.502)}$ & $\mathbf{1 (0.733)}$ & $\mathbf{1 (0.621)}$ & $\mathbf{0 (0.787)}$ \\
L2 & 4 & $\mathbf{1 (0.506)}$ & $1 (0.501)$ & $0 (0.687)$ & $0 (0.754)$ & $1 (0.688)$ \\
L2 & 5 & $0 (0.605)$ & $0 (0.519)$ & $\mathbf{1 (0.585)}$ & $0 (0.581)$ & $0 (0.668)$ \\
\hline
L1 & Query & $\mathbf{0 (0.518)}$ & $1 (1.000)$ & $\mathbf{1 (0.566)}$ & $0 (1.000)$ & $0 (1.000)$ \\
L1 & 1 & $1 (0.936)$ & $1 (0.993)$ & $1 (0.912)$ & $1 (0.612)$ & $0 (0.598)$ \\
L1 & 2 & $0 (0.575)$ & $1 (0.778)$ & $1 (0.513)$ & $\mathbf{1 (0.516)}$ & $0 (0.628)$ \\
L1 & 3 & $1 (0.549)$ & $\mathbf{1 (0.586)}$ & $\mathbf{0 (0.594)}$ & $\mathbf{0 (0.678)}$ & $\mathbf{1 (0.672)}$ \\
L1 & 4 & $\mathbf{0 (0.696)}$ & $1 (0.549)$ & $0 (0.624)$ & $0 (0.788)$ & $1 (0.760)$ \\
L1 & 5 & $0 (0.709)$ & $0 (0.676)$ & $\mathbf{0 (0.512)}$ & $0 (0.556)$ & $0 (0.503)$ \\
\hline
\end{tabular}
\caption{Dominant experts at inference for full parameter MoRe configuration with soft shared routing in query and decoder layers, trained and tested on L1 and L2 reader groups from CELER in the New Sentence settings. Each cell reports the dominant expert index with its average routing weight across all generated scanpath steps in parentheses. The dominant experts that differ between the groups are in bold.}
\label{tab:celer_new_text_l1_l2_full_soft_shared_dominant_experts_all_folds}
\end{table*}

\begin{table*}[ht]
\centering
\small
\begin{tabular}{llccccc}
\hline
Group & Layer & Fold 0 & Fold 1 & Fold 2 & Fold 3 & Fold 4 \\
\hline
L1 & Query & $\mathbf{2 (0.371)}$ & $0 (0.664)$ & $\mathbf{1 (0.493)}$ & $1 (1.000)$ & $0 (0.347)$ \\
L1 & 1 & $2 (0.598)$ & $0 (0.855)$ & $2 (0.683)$ & $2 (0.833)$ & $1 (0.791)$ \\
L1 & 2 & $0 (0.618)$ & $0 (0.987)$ & $1 (0.915)$ & $2 (0.629)$ & $0 (0.915)$ \\
L1 & 3 & $\mathbf{0 (0.485)}$ & $1 (0.526)$ & $\mathbf{1 (0.453)}$ & $\mathbf{0 (0.513)}$ & $0 (0.673)$ \\
L1 & 4 & $2 (0.764)$ & $\mathbf{0 (0.380)}$ & $0 (0.501)$ & $1 (0.653)$ & $1 (0.532)$ \\
L1 & 5 & $2 (0.638)$ & $0 (0.471)$ & $0 (0.422)$ & $1 (0.536)$ & $0 (0.634)$ \\
\hline
L2$_{high}$ & Query & $0 (0.719)$ & $0 (0.941)$ & $2(0.538)$ & $1 (0.989)$ & $0 (0.732)$ \\
L2$_{high}$ & 1 & $2 (0.593)$ & $0 (0.815)$ & $2 (0.703)$ & $2 (0.804)$ & $1 (0.685)$ \\
L2$_{high}$ & 2 & $0 (0.657)$ & $0 (0.798)$ & $1 (0.810)$ & $2 (0.579)$ & $0 (0.724)$ \\
L2$_{high}$ & 3 & $1 (0.470)$ & $1 (0.559)$ & $2 (0.515)$ & $2 (0.459)$ & $0 (0.525)$ \\
L2$_{high}$ & 4 & $2 (0.728)$ & $2 (0.556)$ & $0 (0.571)$ & $1 (0.666)$ & $1 (0.651)$ \\
L2$_{high}$ & 5 & $2 (0.617)$ & $0 (0.530)$ & $0 (0.510)$ & $1 (0.482)$ & $0 (0.651)$ \\
\hline
L2$_{low}$ & Query & $0 (0.999)$ & $0 (0.998)$ & $2 (0.999)$ & $1 (1.000)$ & $0 (1.000)$ \\
L2$_{low}$ & 1 & $2 (0.543)$ & $0 (0.738)$ & $2 (0.726)$ & $2 (0.696)$ & $1 (0.591)$ \\
L2$_{low}$ & 2 & $0 (0.619)$ & $0 (0.743)$ & $1 (0.803)$ & $2 (0.619)$ & $0 (0.733)$ \\
L2$_{low}$ & 3 & $1 (0.527)$ & $1 (0.500)$ & $2 (0.549)$ & $2 (0.587)$ & $\mathbf{1 (0.532)}$ \\
L2$_{low}$ & 4 & $2 (0.755)$ & $2 (0.654)$ & $0 (0.631)$ & $1 (0.733)$ & $1 (0.764)$ \\
L2$_{low}$ & 5 & $2 (0.622)$ & $0 (0.558)$ & $0 (0.547)$ & $\mathbf{2 (0.471)}$ & $0 (0.651)$ \\
\end{tabular}
\caption{Dominant experts at inference for full parameter MoRe configuration with soft shared routing in query and decoder layers, trained and tested on L1, L2 high and low proficiency reader groups from CELER in the New Sentence settings. Each cell reports the dominant expert index with its average routing weight across all generated scanpath steps in parentheses. The dominant experts that differ between the groups are in bold.}
\label{tab:celer_new_text_l1_l2h_l1l_full_soft_shared_dominant_experts_all_folds}
\end{table*}

\begin{table*}[ht]
\centering
\small
\begin{tabular}{llccccc}
\hline
Group & Layer & Fold 0 & Fold 1 & Fold 2 & Fold 3 & Fold 4 \\
\hline
L1 non-dyslexic & Query & $1 (0.999)$ & $\mathbf{1 (0.992)}$ & $\mathbf{0 (0.903)}$ & $0 (0.993)$ & $1 (0.689)$ \\
L1 non-dyslexic & 1 & $1 (0.900)$ & $1 (0.537)$ & $0 (0.959)$ & $\mathbf{0 (0.976)}$ & $0 (0.671)$ \\
L1 non-dyslexic & 2 & $0 (0.952)$ & $0 (0.998)$ & $0 (0.914)$ & $0 (0.999)$ & $1 (0.966)$ \\
L1 non-dyslexic & 3 & $\mathbf{1 (0.816)}$ & $0 (0.868)$ & $\mathbf{0 (0.637)}$ & $1 (0.821)$ & $0 (0.617)$ \\
L1 non-dyslexic & 4 & $0 (0.843)$ & $\mathbf{1 (0.512)}$ & $0 (0.803)$ & $1 (0.581)$ & $0 (0.739)$ \\
L1 non-dyslexic & 5 & $0 (0.766)$ & $\mathbf{0 (0.528)}$ & $0 (0.723)$ & $0 (0.614)$ & $1 (0.666)$ \\
\hline
L1 dyslexic & Query & $1 (0.662)$ & $\mathbf{0 (0.611)}$ & $\mathbf{1 (0.538)}$ & $0 (0.531)$ & $1 (0.995)$ \\
L1 dyslexic & 1 & $1 (1.000)$ & $1 (0.984)$ & $0 (0.531)$ & $\mathbf{1 (0.517)}$ & $0 (0.741)$ \\
L1 dyslexic & 2 & $0 (0.988)$ & $0 (0.646)$ & $0 (1.000)$ & $0 (0.976)$ & $1 (0.997)$ \\
L1 dyslexic & 3 & $\mathbf{0 (0.738)}$ & $0 (0.648)$ & $\mathbf{1 (0.512)}$ & $1 (0.657)$ & $0 (0.626)$ \\
L1 dyslexic & 4 & $0 (0.888)$ & $\mathbf{0 (0.519)}$ & $0 (0.547)$ & $1 (0.594)$ & $0 (0.682)$ \\
L1 dyslexic & 5 & $0 (0.856)$ & $\mathbf{1 (0.720)}$ & $0 (0.812)$ & $0 (0.778)$ & $1 (0.862)$ \\
\end{tabular}
\caption{Dominant experts at inference for full parameter MoRe configuration with soft shared routing in decoder and query layers, trained and tested on L1 non-dyslexic and L1 dyslexic reader groups from CopCo in \textit{New Reader} settings. Each cell reports the dominant expert index with its average routing weight across all generated scanpath steps in parentheses. The dominant experts that differ between the groups are in bold.}
\label{tab:CopCo_new_reader_dyslexic_full_soft_shared_dominant_experts_all_folds}
\end{table*}

\begin{table*}[ht]
\centering
\small
\begin{tabular}{llccccc}
\hline
Group & Layer & Fold 0 & Fold 1 & Fold 2 & Fold 3 & Fold 4 \\
\hline
L1 non-dyslexic & 1 & $\mathbf{2 (0.334)}$ & $2 (0.956)$ & $0 (0.673)$ & $1 (0.882)$ & $2 (0.854)$ \\
L1 non-dyslexic & 2 & $2 (0.495)$ & $2 (0.837)$ & $1 (0.891)$ & $0 (0.979)$ & $1 (0.918)$ \\
L1 non-dyslexic & 3 & $1 (0.795)$ & $1 (0.548)$ & $0 (0.597)$ & $0 (0.454)$ & $\mathbf{1 (0.507)}$ \\
L1 non-dyslexic & 4 & $1 (0.614)$ & $1 (0.589)$ & $2 (0.673)$ & $\mathbf{0 (0.448)}$ & $1 (0.598)$ \\
L1 non-dyslexic & 5 & $1 (0.581)$ & $1 (0.504)$ & $2 (0.505)$ & $2 (0.467)$ & $\mathbf{1 (0.492)}$ \\
\hline
L1 dyslexic & 1 & $0 (0.876)$ & $2 (0.858)$ & $0 (0.690)$ & $1 (0.782)$ & $2 (0.707)$ \\
L1 dyslexic & 2 & $2 (0.827)$ & $2 (0.942)$ & $1 (0.990)$ & $0 (0.850)$ & $1 (0.973)$ \\
L1 dyslexic & 3 & $1 (0.481)$ & $\mathbf{2 (0.392)}$ & $0 (0.481)$ & $0 (0.499)$ & $0 (0.410)$ \\
L1 dyslexic & 4 & $1 (0.377)$ & $1 (0.483)$ & $2 (0.723)$ & $2 (0.566)$ & $\mathbf{0 (0.533)}$ \\
L1 dyslexic & 5 & $1 (0.504)$ & $1 (0.550)$ & $2 (0.463)$ & $2 (0.607)$ & $0 (0.533)$ \\
\hline
L2 & 1 & $0 (0.719)$ & $2 (0.816)$ & $0 (0.468)$ & $1 (0.652)$ & $2 (0.716)$ \\
L2 & 2 & $\mathbf{1 (0.589)}$ & $2 (0.967)$ & $1 (0.816)$ & $0 (0.999)$ & $1 (0.855)$ \\
L2 & 3 & $1 (0.441)$ & $1 (0.494)$ & $\mathbf{2 (0.605)}$ & $0 (0.580)$ & $0 (0.360)$ \\
L2 & 4 & $\mathbf{0 (0.360)}$ & $\mathbf{0 (0.660)}$ & $2 (0.864)$ & $2 (0.481)$ & $1 (0.459)$ \\
L2 & 5 & $\mathbf{0 (0.473)}$ & $1 (0.508)$ & $2 (0.709)$ & $2 (0.626)$ & $0 (0.457)$ \\
\end{tabular}
\caption{Dominant experts at inference for full parameter MoRe configuration with soft shared routing in decoder layers, trained and tested on L1 non-dyslexic, L1 dyslexic and L2 reader groups from CopCo in \textit{New Reader} settings. Each cell reports the dominant expert index with its average routing weight across all generated scanpath steps in parentheses. The dominant experts that differ between the groups are in bold.}
\label{tab:CopCo_new_reader_l1_dysl_l2_decoder_soft_shared_dominant_experts_all_folds}
\end{table*}

\begin{table*}[ht]
\centering
\small
\begin{tabular}{llccccc}
\hline
Group & Layer & Fold 0 & Fold 1 & Fold 2 & Fold 3 & Fold 4 \\
\hline
L2 & 1 & $0 (0.715)$ & $1 (0.532)$ & $1 (0.848)$ & $1 (0.737)$ & $0 (0.998)$ \\
L2 & 2 & $0 (0.817)$ & $1 (1.000)$ & $1 (0.737)$ & $0 (0.624)$ & $1 (1.000)$ \\
L2 & 3 & $0 (0.516)$ & $1 (0.536)$ & $0 (0.666)$ & $0 (0.640)$ & $\mathbf{0 (0.583)}$ \\
L2 & 4 & $1 (0.594)$ & $\mathbf{1 (0.709)}$ & $\mathbf{0 (0.521)}$ & $\mathbf{1 (0.617)}$ & $1 (0.779)$ \\
L2 & 5 & $\mathbf{1 (0.594)}$ & $0 (0.843)$ & $1 (0.778)$ & $1 (0.567)$ & $\mathbf{0 (0.555)}$ \\
\hline
L1 & 1 & $0 (0.933)$ & $1 (0.834)$ & $1 (1.000)$ & $1 (0.989)$ & $0 (0.583)$ \\
L1 & 2 & $0 (0.999)$ & $1 (0.955)$ & $1 (0.998)$ & $0 (0.997)$ & $1 (0.874)$ \\
L1 & 3 & $0 (0.575)$ & $1 (0.598)$ & $0 (0.591)$ & $0 (0.754)$ & $\mathbf{1 (0.611)}$ \\
L1 & 4 & $1 (0.613)$ & $\mathbf{0 (0.587)}$ & $\mathbf{1 (0.588)}$ & $\mathbf{0 (0.654)}$ & $1 (0.704)$ \\
L1 & 5 & $\mathbf{0 (0.644)}$ & $0 (0.642)$ & $1 (0.613)$ & $1 (0.524)$ & $\mathbf{1 (0.747)}$ \\
\end{tabular}
\caption{Dominant experts at inference for full parameter MoRe configuration with soft shared routing in decoder layers, trained and tested on L1 non-dyslexic and L2 reader groups from CopCo in \textit{New Reader} settings. Each cell reports the dominant expert index with its average routing weight across all generated scanpath steps in parentheses. The dominant experts that differ between the groups are in bold.}
\label{tab:CopCo_new_reader_non_dyslexic_decoder_soft_shared_dominant_experts_all_folds}
\end{table*}

\begin{table*}[ht]
\centering
\small
\begin{tabular}{llccccc}
\hline
Group & Layer & Fold 0 & Fold 1 & Fold 2 & Fold 3 & Fold 4 \\
\hline
L1 non-dyslexic & 1 & $0 (0.548)$ & $1 (0.998)$ & $1 (0.848)$ & $1 (0.992)$ & $0 (0.726)$ \\
L1 non-dyslexic & 2 & $0 (0.927)$ & $1 (0.905)$ & $\mathbf{0 (0.888)}$ & $0 (0.999)$ & $1 (0.914)$ \\
L1 non-dyslexic & 3 & $\mathbf{1 (0.510)}$ & $\mathbf{0 (0.576)}$ & $1 (0.681)$ & $\mathbf{0 (0.523)}$ & $1 (0.642)$ \\
L1 non-dyslexic & 4 & $0 (0.630)$ & $0 (0.854)$ & $0 (0.760)$ & $1 (0.716)$ & $0 (0.850)$ \\
L1 non-dyslexic & 5 & $0 (0.817)$ & $1 (0.774)$ & $\mathbf{1 (0.563)}$ & $0 (0.649)$ & $1 (0.750)$ \\
\hline
L1 dyslexic & 1 & $0 (1.000)$ & $1 (0.933)$ & $1 (0.588)$ & $1 (0.614)$ & $0 (1.000)$ \\
L1 dyslexic & 2 & $0 (0.999)$ & $1 (0.986)$ & $\mathbf{1 (0.570)}$ & $0 (0.985)$ & $1 (0.999)$ \\
L1 dyslexic & 3 & $\mathbf{0 (0.886)}$ & $\mathbf{1 (0.654)}$ & $1 (0.648)$ & $\mathbf{1 (0.511)}$ & $1 (0.715)$ \\
L1 dyslexic & 4 & $0 (0.977)$ & $0 (0.639)$ & $0 (0.656)$ & $1 (0.683)$ & $0 (0.723)$ \\
L1 dyslexic & 5 & $0 (0.893)$ & $1 (0.889)$ & $\mathbf{0 (0.609)}$ & $0 (0.826)$ & $1 (0.880)$ \\
\end{tabular}
\caption{Dominant experts at inference for full parameter MoRe configuration with soft shared routing in decoder layers, trained and tested on L1 non-dyslexic and L1 dyslexic reader groups from CopCo in the \textit{New Sentence} settings. Each cell reports the dominant expert index with its average routing weight across all generated scanpath steps in parentheses. The dominant experts that differ between the groups are in bold.}
\label{tab:CopCo_new_text_dyslexic_decoder_soft_shared_dominant_experts_all_folds}
\end{table*}

\begin{table*}[ht]
\centering
\small
\begin{tabular}{llccccc}
\hline
Group & Layer & Fold 0 & Fold 1 & Fold 2 & Fold 3 & Fold 4 \\
\hline
L1 non-dyslexic & 1 & $0 (0.987)$ & $2 (0.587)$ & $1 (0.545)$ & $1 (0.515)$ & $2 (0.519)$ \\
L1 non-dyslexic & 2 & $0 (0.976)$ & $1 (0.641)$ & $1 (0.921)$ & $1 (0.789)$ & $2 (0.798)$ \\
L1 non-dyslexic & 3 & $2 (0.769)$ & $2 (0.927)$ & $\mathbf{2 (0.692)}$ & $\mathbf{2 (0.768)}$ & $\mathbf{0 (0.616)}$ \\
L1 non-dyslexic & 4 & $2 (0.669)$ & $2 (0.750)$ & $\mathbf{0 (0.635)}$ & $2 (0.518)$ & $\mathbf{0 (0.530)}$ \\
L1 non-dyslexic & 5 & $2 (0.505)$ & $\mathbf{2 (0.400)}$ & $2 (0.597)$ & $\mathbf{2 (0.365)}$ & $\mathbf{0 (0.480)}$ \\
\hline
L1 dyslexic & 1 & $0 (0.948)$ & $\mathbf{0 (0.398)}$ & $1 (0.621)$ & $1 (0.541)$ & $2 (0.691)$ \\
L1 dyslexic & 2 & $0 (0.990)$ & $1 (0.535)$ & $1 (0.987)$ & $1 (0.633)$ & $2 (0.726)$ \\
L1 dyslexic & 3 & $2 (0.730)$ & $2 (0.803)$ & $\mathbf{1 (0.419)}$ & $1 (0.507)$ & $2 (0.411)$ \\
L1 dyslexic & 4 & $2 (0.772)$ & $2 (0.695)$ & $1 (0.480)$ & $\mathbf{0 (0.429)}$ & $2 (0.393)$ \\
L1 dyslexic & 5 & $\mathbf{0 (0.512)}$ & $0 (0.514)$ & $2 (0.451)$ & $1 (0.479)$ & $\mathbf{1 (0.451)}$ \\
\hline
L2 & 1 & $0 (0.961)$ & $2 (0.451)$ & $1 (0.502)$ & $1 (0.486)$ & $2 (0.839)$ \\
L2 & 2 & $0 (0.868)$ & $1 (0.752)$ & $1 (0.782)$ & $1 (0.967)$ & $2 (0.997)$ \\
L2 & 3 & $2 (0.763)$ & $2 (0.511)$ & $\mathbf{0 (0.359)}$ & $1 (0.458)$ & $2 (0.871)$ \\
L2 & 4 & $2 (0.795)$ & $\mathbf{0 (0.484)}$ & $1 (0.580)$ & $2 (0.372)$ & $2 (0.549)$ \\
L2 & 5 & $2 (0.588)$ & $0 (0.549)$ & $\mathbf{1 (0.581)}$ & $1 (0.485)$ & $\mathbf{2 (0.503)}$ \\
\end{tabular}
\caption{Dominant experts at inference for full parameter MoRe configuration with soft shared routing in decoder layers, trained and tested on L1 non-dyslexic, L1 dyslexic, and L2 reader groups from CopCo in the \textit{New Sentence} settings. Each cell reports the dominant expert index with its average routing weight across all generated scanpath steps in parentheses. The dominant experts that differ between the groups are in bold.}
\label{tab:CopCo_new_text_l1_dysl_l2_decoder_soft_shared_dominant_experts_all_folds}
\end{table*}

\begin{table*}[ht]
\centering
\small
\begin{tabular}{llccccc}
\hline
Group & Layer & Fold 0 & Fold 1 & Fold 2 & Fold 3 & Fold 4 \\
\hline
L2 & Query & $\mathbf{0 (0.982)}$ & $1 (0.764)$ & $\mathbf{0 (0.608)}$ & $0 (1.000)$ & $0 (0.999)$ \\
L2 & 1 & $1 (1.000)$ & $\mathbf{1 (0.517)}$ & $0 (0.771)$ & $\mathbf{0 (0.629)}$ & $\mathbf{0 (0.598)}$ \\
L2 & 2 & $1 (0.997)$ & $0 (1.000)$ & $0 (0.717)$ & $0 (0.985)$ & $0 (0.999)$ \\
L2 & 3 & $1 (0.728)$ & $\mathbf{0 (0.894)}$ & $0 (0.567)$ & $\mathbf{1 (0.741)}$ & $1 (0.753)$ \\
L2 & 4 & $\mathbf{1 (0.685)}$ & $0 (0.959)$ & $\mathbf{0 (0.717)}$ & $\mathbf{1 (0.821)}$ & $0 (0.773)$ \\
L2 & 5 & $1 (0.869)$ & $1 (0.510)$ & $0 (0.771)$ & $1 (0.826)$ & $1 (0.825)$ \\
\hline
L1 & Query & $\mathbf{1 (0.837)}$ & $1 (0.999)$ & $\mathbf{1 (0.887)}$ & $0 (0.911)$ & $0 (0.802)$ \\
L1 & 1 & $1 (0.972)$ & $\mathbf{0 (0.531)}$ & $0 (0.950)$ & $\mathbf{1 (0.638)}$ & $\mathbf{1 (0.582)}$ \\
L1 & 2 & $1 (0.548)$ & $0 (0.896)$ & $0 (0.995)$ & $0 (0.813)$ & $0 (0.833)$ \\
L1 & 3 & $1 (0.512)$ & $\mathbf{1 (0.661)}$ & $0 (0.536)$ & $\mathbf{0 (0.588)}$ & $1 (0.733)$ \\
L1 & 4 & $\mathbf{0 (0.649)}$ & $0 (0.781)$ & $\mathbf{1 (0.604)}$ & $\mathbf{0 (0.588)}$ & $0 (0.681)$ \\
L1 & 5 & $1 (0.697)$ & $1 (0.680)$ & $0 (0.674)$ & $1 (0.583)$ & $1 (0.580)$ \\
\end{tabular}
\caption{Dominant experts at inference for full parameter MoRe configuration with soft shared routing in query and decoder layers, trained and tested on L1 non-dyslexic and L2 reader groups from CopCo in the \textit{New Sentence} settings. Each cell reports the dominant expert index with its average routing weight across all generated scanpath steps in parentheses. The dominant experts that differ between the groups are in bold.}
\label{tab:CopCo_new_text_non_dyslexic_full_soft_shared_dominant_experts_all_folds}
\end{table*}


\end{document}